\ifdefined\OCFlowDocumentClassLoaded
\else
\documentclass{article}
\fi
\usepackage{iclr2027_conference,times}
\iclrfinalcopy

\usepackage[utf8]{inputenc}
\usepackage[T1]{fontenc}
\usepackage{xcolor}
\usepackage{hyperref}
\usepackage{url}
\usepackage{kotex}
\usepackage{booktabs,amsfonts,amsmath,amssymb,multirow,graphicx,rotating,xspace}
\usepackage{nicefrac,microtype,textcomp,etoolbox}
\usepackage{tabularx}
\hypersetup{hidelinks,pdfauthor={},pdftitle={Optimal Crystal Flow for Fast and Reliable Crystal Generation}}

\DeclareMathOperator*{\argmin}{arg\,min}

\title{Optimal Crystal Flow for \\ Fast and Reliable Crystal Generation}

\author{
Seunghoon Yi\\
Seoul National Univ. \\
\texttt{jaguar6182@snu.ac.kr} \\
\And
Youngwoo Cho \\ 
KIAS \\
\texttt{cyw314@kias.re.kr} \\
\And
Jaehoon Hahm \\
UIUC \\
\texttt{jh141@illinois.edu}\\
\And
Jeongwoo Shin \\
Seoul National Univ. \\
\texttt{swswss@snu.ac.kr} \\
\And
Jaegul Choo \\
KAIST \\
\texttt{jchoo@kaist.ac.kr} \\
\And
Soo Kyung Kim$^{\dagger}$ \\
Ewha Womans Univ. \\
\texttt{sookim@ewha.ac.kr} \\
\And
Joonseok Lee$^{\dagger}$ \\
Seoul National Univ., Hanwha Aerospace \\
\texttt{joonseok@snu.ac.kr} \\
\And
Hongkee Yoon$^{\dagger}$ \\
Kangwon National Univ. \\
\texttt{hongkeeyoon@kangwon.ac.kr}
}

\begin{document}

\maketitle
{\renewcommand{\thefootnote}{}\footnotetext{$^{\dagger}$Corresponding authors.}}

\begin{abstract}
\textit{De novo} crystal generation aims to discover novel materials by exploring the vast combinatorial space of atomic species and lattice geometries.
While recent models based on diffusion and flow matching have shown strong generative capabilities, they often require a large number of sampling steps. More importantly, they struggle to generate reliable structures in out-of-distribution regimes, especially for systems larger than those seen during training.
To address these limitations, we introduce \textbf{Optimal Crystal Flow} (OCFlow), a flow matching framework that shortens conditional coordinate displacements by resolving \textit{intra-sample} ambiguity within each crystal.
Experiments on the MP-20 and MPTS-52 benchmarks show that OCFlow is superior to or competitive with state-of-the-art baselines in sample validity and stability, with particularly strong performance on larger out-of-distribution systems while remaining effective with as few as ten network function evaluations.
Together, these results show that per-structure optimal couplings provide both efficient sampling and robust generalization in crystal generation.
\end{abstract}

\section{Introduction}

Designing novel crystal structures with desired functional properties has been a long-standing goal in materials science~\citep{maddox1988crystals}, motivating large-scale efforts to catalog and screen candidate materials~\citep{materials_project}.
Yet identifying geometrically valid and chemically plausible configurations requires navigating an enormous joint space of compositions and atomic geometries, where rule-based search is infeasible at scale.
Generative models address this search bottleneck by learning from known materials a distribution from which plausible structures can be sampled directly.

Diffusion and flow matching (FM)~\citep{ddpm,flow_matching} have recently emerged as powerful frameworks for learning complex data distributions.
In crystal generation, early models such as CDVAE~\citep{xie2022crystal} and DiffCSP~\citep{jiao2023crystal} extended deep generative modeling to periodic structures, enabling the joint generation of lattice, fractional coordinates, and atomic species.
Recent studies formulate crystal generation with continuous-time dynamics for lattice and coordinates, together with discrete diffusion~\citep{austin2021structured} or FM~\citep{campbell2024generative} for atomic species~\citep{miller2024flowmm,zeni2025mattergen}.
Building upon these advances, subsequent studies explored more efficient representations of the atomic compositional space~\citep{luo2024crystalflow}, the use of lattice symmetry or space-group information~\citep{diffcsp_pp, wyckoff_transformer, levysymmcd}, and latent-space diffusion to further improve generation quality~\citep{joshi2025all}.

Despite this progress, two practical challenges remain for applying crystal generators to materials discovery: (i) the inference-time sampling cost, typically measured by the number of network function evaluations (NFEs), and (ii) generalization beyond the training distribution, particularly to larger structures.
First, existing methods often require hundreds to thousands of network evaluations to generate high-quality samples, limiting the throughput required for large-scale materials screening.
Because each additional sampling step requires further network evaluations, the computational cost grows with the number of steps and can become a bottleneck when generating large candidate sets for high-throughput materials screening.
Flow-based approaches~\citep{miller2024flowmm,luo2024crystalflow} can reduce this budget to around 100 NFEs.
While this improves sampling efficiency, sample stability remains limited, and generation quality at substantially lower budgets, such as 10 NFEs, remains largely unexplored.

Second, materials discovery often requires generating structures beyond the training distribution, particularly systems larger than those covered by the dataset.
Although recent models~\citep{diffcsp_pp, miller2024flowmm, luo2024crystalflow, joshi2025all} achieve high uniqueness and novelty, we observe a sharp drop in sample validity together with large structural changes during relaxation once the system size exceeds the training range.
Based on these observations, we hypothesize that inefficient coordinate path construction contributes to both high sampling costs and limited extrapolation to larger systems.

In the FM framework, the coupling between prior and data endpoints determines the conditional training paths. Rectified Flow~\citep{liu2023flow} refines endpoint couplings through reflow, while minibatch OT-CFM~\citep{tong2024improving} uses transport-based pairings within each batch.
Multisample Flow Matching formalizes minibatch couplings with prescribed marginals and analyzes their relation to flow straightness~\citep{pooladian2023multisample}. These methods address coupling between samples, leaving the correspondence between atomic sites within each crystal pair as a separate choice.

For crystal structures, even within a given prior-data pair, periodic images, global translations, and atom orderings can represent the same physical crystal.
Different representations can therefore induce different correspondences between atomic sites and different coordinate paths.
We refer to this ambiguity within each crystal as \emph{intra-sample ambiguity}.
Arbitrary site correspondences can induce unnecessarily long and variable coordinate paths, making few-step integration more difficult and potentially limiting extrapolation towards larger systems.
To resolve this intra-sample ambiguity, we introduce \textbf{Optimal Crystal Flow} (OCFlow), an FM framework that constructs \emph{translation-aligned Cartesian optimal couplings} (OCs).
In each prior-data pair, we first search for a favorable translation of the prior, then match the sites to minimize the transport cost within each structure.

Our contributions are threefold.
First, we introduce translation-aligned Cartesian OC for coordinate flow matching, accounting for both the translation and the geometry of the crystal cell.
Second, we show that this coupling approach improves the speed-quality trade-off and is particularly useful for out-of-distribution (OOD) generation, where it achieves substantially improved validity, convergence, and hull-based stability of the generated structures.
Third, we systematically compare the results of few-step \textit{de novo} crystal generation, assessing the energetic stability of generated structures using machine learning interatomic potentials (MLIPs).

\section{Preliminaries}
\label{sec:prelim}
This section first reviews the representation of crystal structures and the FM formulation used throughout this work.
We then discuss the role of endpoint couplings and the crystal-specific intra-sample ambiguity that motivates our method.

\subsection{Crystal Representation}

\label{sec:crystal_rep}
A crystal structure is represented as $(\mathbf{L}, \mathbf{X}, S)$, where $\mathbf{L}$ defines the lattice basis, $\mathbf{X}$ gives the atomic positions in fractional coordinates relative to this basis, and $S$ denotes the atomic species.
We represent the lattice $\mathbf{L}$ using six unit-cell parameters $(a,b,c,\alpha,\beta,\gamma)$, and denote its lattice vector matrix by $\mathbf{L_M}\in\mathbb{R}^{3\times3}$. Hence, the Cartesian coordinates become $\mathbf{X}\mathbf{L_M}$.
For a crystal with $N$ atoms, $\mathbf{X}\in\mathbb{T}^{N\times3}$ denotes the fractional coordinates, where $\mathbb{T}^{3}=\mathbb{R}^{3}/\mathbb{Z}^{3}$. The species labels are given by $S\in[Z]^N$, where $[Z]=\{1,\ldots,Z\}$ and $Z$ denotes the number of possible atomic species.

Accordingly, crystal generation operates on a joint space combining Euclidean continuous variables, periodic continuous variables, and categorical variables.
Existing generators based on diffusion or FM differ in the dynamics assigned to each component while operating on the same joint space.
In a general FM framework, a network $\phi_\theta$ receives the noisy triple $(\mathbf{L}_t, \mathbf{X}_t, S_t)$ together with time $t$ as input and predicts the corresponding outputs for the three components: 
\begin{equation}
\big(v^{\mathbf{L}}_\theta,\; v^{\mathbf{X}}_\theta,\; v^{S}_\theta\big) \;=\; \phi_\theta\!\big(\mathbf{L}_t, \mathbf{X}_t, S_t,\, t\big),
\label{eq:joint-velocity}
\end{equation}
where $v^{\mathbf{L}}_\theta$ and $v^{\mathbf{X}}_\theta$ denote the marginal velocity fields on the Euclidean lattice space and on the torus, respectively. $v^{S}_\theta$ represents a per-atom predictive distribution over the species labels in $[Z]$.

\subsection{Flow Matching and Endpoint Couplings}
\label{sec:coupling}
\vspace{-7pt}
\begin{figure}[t]
    \centering
    \includegraphics[width=0.9\linewidth]{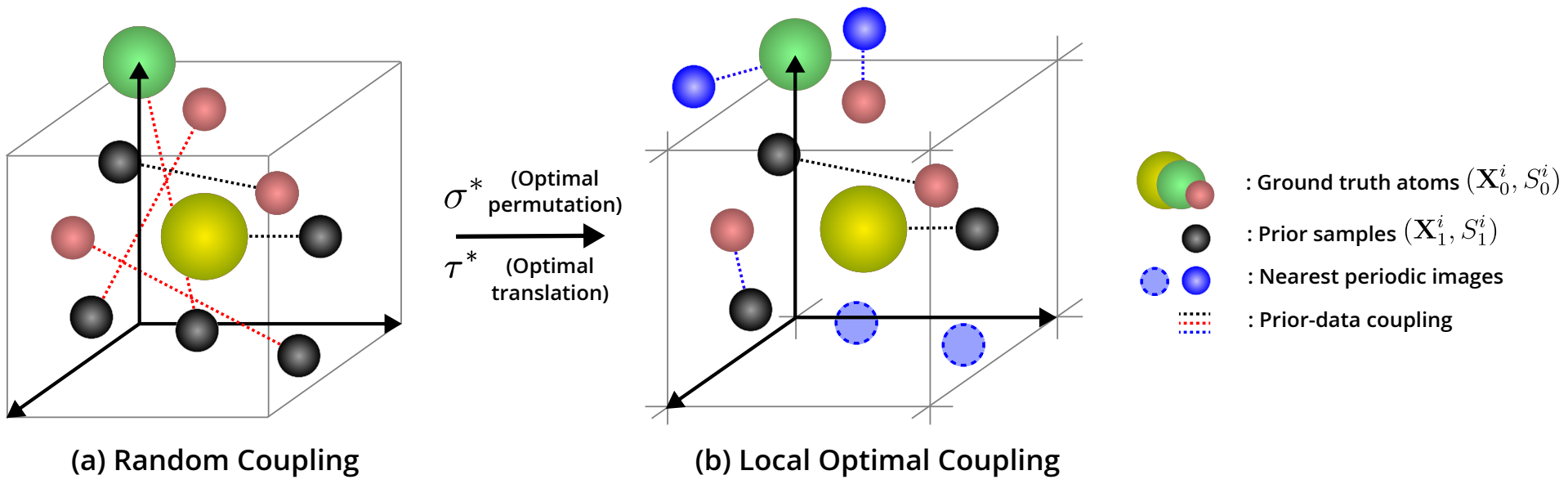}
    \vspace{-7pt}
    \caption{\textbf{Comparison of coupling schemes for crystal generation.}
    \textbf{(a) Random coupling.} \textbf{(b) Per-structure translation-aligned Cartesian OC (Ours).} 
    Using an $ABX_3$ perovskite as an example, we illustrate how prior sites
    $(\mathbf{X}_1, \mathbf{S}_1)$ are matched to data sites
    $(\mathbf{X}_0, \mathbf{S}_0)$ by solving the translation-aligned Cartesian OC under the periodic minimum-image distance. 
    The blue sites denote the nearest periodically equivalent representatives of the matched prior sites,
    and the blue dashed lines indicate the resulting optimal correspondences, replacing the random correspondences shown in red.}
    \vspace{-7pt}
    \label{fig:optimal_coupling}
\end{figure}

Let $x_t \sim p_t$ denote a sample at time $t\in[0,1]$ from the marginal distribution $p_t$ along the flow.
Throughout the paper, we use $p_0$ for the data distribution and $p_1$ for a simple prior on $\mathbb{R}^d$.
Given a coupling $\pi \in \Pi(p_0,p_1)$, FM learns a time-dependent velocity field $v_\theta:\mathbb{R}^d\times[0,1]\rightarrow\mathbb{R}^d$ by regressing onto the velocity field induced by a prescribed conditional path between endpoint pairs $(x_0,x_1)\sim\pi$~\citep{flow_matching}.
For the linear path $x_t=(1-t)x_0+t x_1$, the target velocity becomes $u_t(x_0,x_1)=x_1-x_0$, and the training loss is given by:
\vspace{-3pt}
\begin{equation}
    \mathcal{L}_{\mathrm{FM}}(\theta)
    =
    \mathbb{E}_{t\sim U[0,1],\,(x_0,x_1)\sim\pi}
    \left[
        \left\|v_\theta(x_t,t)-u_t(x_0,x_1)\right\|_2^2
    \right].
    \label{eq:fm}
\end{equation}
The coupling $\pi$ determines which prior endpoint is connected to which data endpoint and therefore directly determines the conditional paths seen during training.
If $x_0$ and $x_1$ are paired independently, conditional paths can cross even when each individual path is linear, making the marginal velocity field harder to approximate with few integration steps.
Rectified Flow~\citep{liu2023flow} refines endpoint couplings, while optimal-transport conditional flow matching (OT-CFM)~\citep{tong2024improving} uses transport assignments to reduce this effect.
In minibatch OT-CFM, data and prior batches $\{x_0^b\}_{b=1}^{B}$ and $\{x_1^b\}_{b=1}^{B}$ are paired by
\vspace{-5pt}
\begin{equation}
    \pi^\star
    =
    \argmin_{\pi \in S_B}
    \sum_{b=1}^{B}
    \left\|x_0^b-x_1^{\pi(b)}\right\|_2^2,
    \label{eq:batch-ot}
\end{equation}
where $B$ is the batch size and $S_B$ is the permutation group on $\{1,\ldots,B\}$.
This minibatch assignment solves an empirical optimal transport problem between the data and prior samples within each batch.
As an \emph{inter-sample} operation, it determines which data sample is paired with which prior sample.

\subsection{Intra-sample Ambiguity in Crystals}
\label{sec:intra}
Even after selecting a prior-data pair, crystals retain an \emph{intra-sample} ambiguity.
For molecules, global translations and rotations yield physically equivalent configurations, and Equivariant Flow Matching exploits both through centering and Kabsch alignment~\citep{klein2023equivariant}.
For a crystal, however, lattice periodicity restricts its symmetry operations to a discrete space group~\citep{adams2023crystallographic}: rotating the atomic positions by an arbitrary angle while leaving the lattice unchanged generally yields a different crystal; therefore, rotation cannot be utilized freely for alignment.
The remaining freedom lies in a common translation on the torus, the choice of periodic images, and joint permutations of coordinates and species labels~\citep{miller2024flowmm}, which can induce different site correspondences and unnecessarily long conditional paths, as illustrated in Figure~\ref{fig:optimal_coupling}.

Existing flow-based crystal generators~\citep{miller2024flowmm,luo2024crystalflow} account for periodicity when computing coordinate displacements between paired sites. They pair prior and data sites according to the stored atom order, although this order has no physical significance.
OMatG~\citep{hollmer2025omatg} offers optional site matching within each prior--data pair using minimum image distances in fractional coordinates. For linear coordinate paths, it then subtracts the mean matched displacement from each atom's coordinate velocity target.
However, translating the prior can change both the nearest periodic images and the optimal site assignment, and these changes cannot be fully addressed by subtracting the mean displacement after matching.
Further, matching in fractional coordinates can be suboptimal in Cartesian space when the lattice vectors differ in length or are nonorthogonal.

To address these issues, we introduce \textbf{translation-aligned Cartesian OC}. We search for a favorable translation of the prior before site assignment and use the data-cell Cartesian metric for both periodic image selection and matching cost, as detailed in the following section.
Table~\ref{tab:coupling-comparison} compares these choices with existing approaches in terms of translation, rotation, periodic images, and distance.
Figure~\ref{fig:coupling-toy} in Appendix~\ref{sec:coupling-comparison} schematically illustrates the rotation and translation cases.

\section{Method}
\label{method}

OCFlow jointly models the lattice, fractional coordinates, and atomic species using a shared network $\phi_\theta$, while constructing a translation-aligned Cartesian OC for the coordinate channel of each training pair.
The lattice and fractional coordinates share a structural time $t\in[0,1]$, while the atomic species use an independent time $s\in[0,1]$.
We first describe prior matching and the resulting coordinate dynamics, followed by the lattice and species dynamics and the sampling procedure.

\subsection{Translation-aligned Cartesian Optimal Coupling via Prior Matching}

\label{sec:prior-matching}

Let $\mathbf{X}_0\in\mathbb{T}^{N\times3}$ be the fractional coordinates of a data crystal with $N$ atoms, and $\mathbf{X}_1\in\mathbb{T}^{N\times3}$ be the fractional coordinates of a sampled prior with $N$ sites.
The data lattice matrix $\mathbf{L_M}_0 \in\mathbb{R}^{3\times3}$ has the lattice vectors as its rows.
For $z\in\mathbb{R}^3$, we define the wrapping operator $\Phi(z)=z-\operatorname{round}(z)\in[-1/2,1/2]^3$, where round is applied elementwise.
For a fractional translation $\boldsymbol{\tau}\in\mathbb{T}^3$, we define the wrapped displacement from data site $i$ to the translated prior site $j$ as $d_{ij}(\boldsymbol{\tau})=\Phi(\mathbf{X}_{1,j}-\boldsymbol{\tau}-\mathbf{X}_{0,i})$.

Componentwise wrapping selects the nearest periodic image in fractional Euclidean distance. For a nonorthogonal cell, however, this image may not be the nearest in Cartesian distance. We therefore compare the wrapped image with its neighboring periodic images using the data-cell Cartesian metric and select the candidate closest to data site $i$:
\begin{equation}
    \mathbf{k}_{ij}^{\star}(\boldsymbol{\tau})
    \in \argmin_{\mathbf{k}\in\mathcal{N}}
    \left\|
        (d_{ij}(\boldsymbol{\tau})+\mathbf{k})\mathbf{L_M}_0
    \right\|_2^2,
    \qquad
    \mathcal{N}=\{-1,0,1\}^3.
    \label{eq:image-selection}
\end{equation}
Here, $\mathbf{k}$ is an integer image shift along the lattice vectors, and right multiplication by $\mathbf{L_M}_0$ maps a fractional displacement to Cartesian coordinates.
Using the selected image, we define the fractional displacement $\Delta_{ij}(\boldsymbol{\tau})$ of each prior-data pair and its squared Cartesian length $C_{ij}(\boldsymbol{\tau})$ as
\begin{equation}
    \Delta_{ij}(\boldsymbol{\tau})
    = d_{ij}(\boldsymbol{\tau})
      +\mathbf{k}_{ij}^{\star}(\boldsymbol{\tau}),
    \qquad
    C_{ij}(\boldsymbol{\tau})
    = \left\|
        \Delta_{ij}(\boldsymbol{\tau})\mathbf{L_M}_0
      \right\|_2^2.
    \label{eq:cartesian-matching-cost}
\end{equation}
For a given translation and permutation, the total matching cost is the sum of the costs of all matched site pairs. We seek a translation and a permutation that minimize this sum:
\vspace{-3pt}
\begin{equation}
    (\boldsymbol{\tau}^{\star},\sigma^{\star})
    \in \argmin_{\substack{\boldsymbol{\tau}\in\mathbb{T}^3, \sigma\in S_N}}
    \sum_{i=1}^{N} C_{i,\sigma(i)}(\boldsymbol{\tau}),
    \label{eq:joint-translation-permutation}
\end{equation}
where $S_N$ is the permutation group on $\{1,\ldots,N\}$ and $\sigma(i)$ is the prior site assigned to data site $i$.

To avoid repeatedly solving the site assignment during the translation search, we first estimate the translation using nearest neighbor costs. We score a $4\times4\times4$ grid of fractional translations by summing nearest neighbor costs from data to prior and from prior to data. For this preliminary score, we use componentwise wrapped displacements measured in the Cartesian distance.
We select the grid translation with the lowest preliminary score. At this translation, we identify the translated prior site with the smallest $C_{ij}(\boldsymbol{\tau})$ for each data site. We then subtract the mean of the corresponding displacements $\Delta_{ij}(\boldsymbol{\tau})$ from all translated prior coordinates, yielding the refined translation $\widehat{\boldsymbol{\tau}}$.
With this translation fixed, we solve the site assignment once using the Hungarian algorithm~\citep{hungarian_matching}:
\vspace{-3pt}
\begin{equation}
    \widehat{\sigma}
    \in \argmin_{\sigma\in S_N}
    \sum_{i=1}^{N}
    C_{i,\sigma(i)}(\widehat{\boldsymbol{\tau}}).
    \label{eq:local-ot}
\end{equation}
Since the species labels of all prior sites are masked in unconditional generation, we match prior and data sites regardless of species.
Only the sampled prior coordinates $\mathbf{X}_1$ are translated and permuted, while the data coordinates $\mathbf{X}_0$ and their species labels $S_0$ remain in their original order.

\subsection{Coordinate Dynamics}

\label{sec:local_otcfm}

The coordinate target is constructed by applying the translation and permutation obtained as described in Section~\ref{sec:prior-matching} to the sampled prior.
While the assignment $\widehat{\sigma}$ remains unchanged, the translation is updated to $\widehat{\boldsymbol{\tau}}+\boldsymbol{\mu}$, where  $\boldsymbol{\mu}=N^{-1}\sum_{i=1}^{N} \Delta_{i,\widehat{\sigma}(i)}(\widehat{\boldsymbol{\tau}})$ is the mean displacement.
We then reselect the periodic images and denote the resulting fractional displacement from data site $i$ to its matched prior image by $\widehat{\mathbf{U}}_i$. Following \citet{miller2024flowmm}, we subtract the mean of these displacements to obtain the coordinate velocity target:
\vspace{-3pt}
\begin{equation}
    \mathbf{U}_{\mathbf{X},i}
    = \widehat{\mathbf{U}}_i-\overline{\mathbf{U}},\quad
    \text{where}\quad
    \widehat{\mathbf{U}}_i
    = \Delta_{i,\widehat{\sigma}(i)}
      (\widehat{\boldsymbol{\tau}}+\boldsymbol{\mu}),
    \qquad
    \overline{\mathbf{U}}
    = \frac{1}{N}\sum_{j=1}^{N}\widehat{\mathbf{U}}_j.
\label{eq:centered-displacement}
\end{equation}
For the given assignment and selected periodic images, this centering minimizes the total squared Cartesian displacement over common translations. Then, the coordinate path becomes
\begin{equation}
    \widetilde{\mathbf{X}}_t
    =
    \mathbf{X}_0+t\mathbf{U}_{\mathbf{X}},
    \qquad
    \bar{\mathbf{X}}_t
    =
    \Phi(\widetilde{\mathbf{X}}_t),
    \label{eq:local-ot-path}
\end{equation}
where $\Phi$ is applied to each atom coordinate. We note that the matching uses the Cartesian distance of the data cell, while the path and velocity target remain in fractional coordinates. Appendix~\ref{sec:coupling-comparison} relates each of these choices to Equations~\eqref{eq:image-selection}-\eqref{eq:centered-displacement} and compares them with existing couplings. With $\bar{\mathbf{X}}_t$ as the coordinate input, we train the coordinate velocity field using the Huber
loss~\citep{huberloss}:
\begin{equation}
    \mathcal{L}_{\mathbf{X}}(\theta)
    = \mathbb{E}\left[
        \ell_{\mathrm{Huber}}\left(
            v^{\mathbf{X}}_\theta
            (\mathbf{L}_t,\bar{\mathbf{X}}_t,S_s,t,s)
            - \mathbf{U}_{\mathbf{X}} \right)
    \right],
    \label{eq:loss-coord}
\end{equation}
where $v^{\mathbf{X}}_\theta$ denotes the predicted coordinate velocity of the joint network $\phi_\theta$ from Equation~\eqref{eq:joint-velocity}.

\subsection{Lattice and Species Dynamics}
\label{sec:lattice_species}

\textbf{Lattice.}
We parameterize the lattice by the upper-triangular Cholesky factor of its metric tensor, which encodes the six cell parameters $(a,b,c,\alpha,\beta,\gamma)$.
We use a log-normal prior $p_1^{\mathbf{L}}$ matched to the dataset's empirical lattice statistics, following \citet{miller2024flowmm}. 
The conditional path is the linear interpolant
\vspace{-5pt}
\begin{equation}
    \mathbf{L}_t = (1-t)\mathbf{L}_0+t\mathbf{L}_1,
    \qquad 
    U_{\mathbf{L}} = \mathbf{L}_1-\mathbf{L}_0,
\end{equation}
where $\mathbf{L}_0$ and $\mathbf{L}_1$ denote the data and prior lattice representations, respectively, and the lattice loss is
\begin{equation}
    \mathcal{L}_{\mathbf{L}}(\theta) =
    \mathbb{E}\left[
        \left\| v^{\mathbf{L}}_\theta
        (\mathbf{L}_t,\bar{\mathbf{X}}_t,S_s,t,s)
        - U_{\mathbf{L}} \right\|_2^2 \right].
    \label{eq:loss-lattice}
\end{equation}
\textbf{Atomic Species.}
The composition evolves on the augmented state space $\{1,\ldots,Z\}\cup\{\mathbf{m}\}$, where $\mathbf{m}$ is an absorbing mask token. 
We use an absorbing-mask categorical corruption process~\citep{austin2021structured} together with discrete FM~\citep{campbell2024generative}.
At $s=0$, each atom carries its data label $S_{0,i}$, while at $s=1$ all atoms are masked. During training, each site retains its data label with probability $1-s$ and is replaced by the mask token with probability $s$.
During generation, masked sites are progressively unmasked as
$s$ decreases. When a masked site $i$ is selected for unmasking,
its species is sampled from the categorical distribution predicted
by the species head,
\begin{equation}
    \hat{S}_{0,i}
    \sim
    \operatorname{Cat}\!\left(
        v^S_\theta
        (\mathbf{L}_t,\bar{\mathbf{X}}_t,S_s,t,s)_i
    \right).
\end{equation}
Once a site is unmasked, its sampled species remains fixed for the rest of the generation process.

The species head $v^S_\theta$ returns a categorical distribution over $\{1, \ldots, Z\}$ for each masked atom, predicting its data label. Finally, the species loss is the masked cross-entropy
\begin{equation}
    \mathcal{L}_S(\theta)
    = \mathbb{E}\left[
        \sum_{i\, :\, S_{s, i} = \mathbf{m}}
        -\log v^S_\theta(\mathbf{L}_t, \bar{\mathbf{X}}_t, S_s, t, s)_{i,\, S_{0,i}}
    \right].
    \label{eq:loss-species}
\end{equation}

\textbf{Total objective.}
The lattice and coordinate channels share the time $t$, while the species channel uses an independent time $s$.
The full training loss is a weighted sum of the per-channel objectives,
\begin{equation}
    \mathcal{L}(\theta)
    = \mathbb{E}_{\substack{t, s}}
    \left[
        \lambda_\mathbf{X} \mathcal{L}_\mathbf{X}(\theta) + \lambda_\mathbf{L} \mathcal{L}_\mathbf{L}(\theta) + \lambda_S \mathcal{L}_S(\theta)
    \right],
    \label{eq:total-loss}
\end{equation}

where we use scalar loss weights $\lambda_\mathbf{X} : \lambda_\mathbf{L} : \lambda_S = 100:2:1$ across all datasets and experiments. 
A single network $\phi_\theta$ is shared across the three channels, with the structural velocities and species posterior obtained as in Equation~\eqref{eq:joint-velocity}. The training distributions for $t$ and $s$ are detailed in Appendix~\ref{sec:appendix-experimental}.

\subsection{Flow-Based Crystal Sampling}
\label{sec:sampling}

At inference time, we integrate the lattice and coordinate flows from $t=1$ to $0$ using a fixed-step Euler scheme.
The species channel starts from the fully masked state at $s=1$ and is progressively unmasked toward $s=0$ using the discrete transition rule and the categorical predictions of the species head.
Following the inference anti-annealing of FlowMM~\citep{miller2024flowmm}, we rescale the structural velocities during sampling by $c(1+r\tau)$, where $\tau=1-t$.
The coordinate and lattice channels use separate values of $c$ and $r$ (see Appendix~\ref{sec:appendix-inference}).
Since each sampling step requires a single network evaluation, the number of steps equals the NFE. Sampling hyperparameters are tuned independently for each method and NFE budget, using smaller velocity scales at 10 NFEs to accommodate the larger Euler steps.
We note that the translation alignment and Hungarian matching are only performed during training.

\section{Experiments and Results}
\label{sec:exp}
We evaluate how the optimal coordinate paths in OCFlow influence \textit{de novo} crystal generation in two regimes: in-distribution (ID) generation with the number of atoms sampled from the training distribution, and OOD generation on systems larger than those seen during training.
We compare OCFlow against eight baselines with public implementations on MP-20~\citep{xie2022crystal,materials_project} and four on MPTS-52~\citep{baird2024matbench}. 
These comparisons cover both ID and OOD generation, with MiAD evaluated only in ID as its native MP-20 sampler cannot cover the full OOD range of 21--52 atoms. Appendices~\ref{sec:appendix-experimental}--\ref{sec:fulltables} provide details on training, sampling, and evaluation metrics, along with the complete results.

\subsection{Experimental Setup}
\label{sec:setup}

\textbf{Backbone architecture.}
We construct the denoiser $\phi_\theta$ as a 3-layer GemNet~\citep{gasteiger2021gemnet} with hidden and edge embedding dimensions of 512, totaling roughly 43M parameters.
This backbone is shared across the lattice, coordinate, and species channels, and we use the same configuration for both benchmarks.

\textbf{Datasets.}
We train on MP-20~\citep{xie2022crystal,materials_project}, a Materials Project subset with at most 20 atoms per cell, and MPTS-52~\citep{baird2024matbench}, which extends the same source to 52 atoms with a chronological train and test split.
In ID, we sample the number of atoms $\mathcal{N}$ from the corresponding empirical training distribution, following FlowMM~\citep{miller2024flowmm}.
To evaluate models trained on MP-20 in the OOD setting,we sample $\mathcal{N}$ from MPTS-52 structures with more than 20 atoms per unit cell.
For the MPTS-52 OOD experiment, we instead sample $\mathcal{N}$ uniformly from $[53,70]$, beyond the training range.

\textbf{Evaluation metrics.}
We report joint structural and compositional validity (Valid), energetic stability ($E_f$, $E_{\rm hull}$, S.U.N.\ and M.S.U.N.), and relaxation metrics ($|\Delta E|$, $\Delta S$ and Conv.).
Structural validity requires all interatomic distances within a structure to exceed 0.5~\AA, while compositional validity checks charge neutrality using SMACT~\citep{davies2019smact}.

To evaluate $|\Delta E|$, $\Delta S$ and Conv., we perform structural relaxation using \texttt{MACE-MPA-0}~\citep{batatia2022mace,batatia2023foundation}, a widely used MLIP model, for up to 500 steps.
The minimum-image root mean square deviation (RMSD) $\Delta S$ (\AA) measures the structural deviation between each generated structure and its relaxed counterpart, while Conv. denotes the fraction of converged relaxations.
We report the medians of per-atom absolute energy change $|\Delta E|$ and of $\Delta S$, where smaller values indicate less adjustment during relaxation.
For energetic stability, mean formation energy $E_f$, mean energy above hull $E_{\rm hull}$, and S.U.N.\ and M.S.U.N.\ rates on generated structures before relaxation are reported, following LeMat-GenBench~\citep{betala2025lemat}.

\subsection{In-distribution Generation}
\label{sec:indist}

\begin{table}[t]
\centering
\scriptsize
\newcommand{\idmetric}[2]{\mbox{#1\hspace{0.5pt}\scalebox{0.6}{\normalfont(#2)}}}
\caption{
\textbf{ID generation on MP-20 and MPTS-52.}
Evaluation uses 5,000 generated structures per run on MP-20 and 2,500 on MPTS-52.
Baselines use their default sampling budgets, and OCFlow uses 10, 100, and 1,000 NFEs.
Rates are in percentages; $|\Delta E|$, $E_{\rm hull}$, and $E_f$ are in eV/atom, and $\Delta S$ is in \AA.
$E_f$, $E_{\rm hull}$, S.U.N., and M.S.U.N.\ are evaluated using unrelaxed structures, whereas $|\Delta E|$, $\Delta S$, and Conv.\ are computed from MACE-MPA-0 relaxation up to 500 steps.
Values in parentheses are standard deviations over three independent runs; see Appendix~\ref{sec:addi_sampling} for details.
Within each dataset, the best and second-best values in each column are shown in bold and underlined, respectively.
}
\label{tab:indist}
\setlength{\tabcolsep}{2.2pt}
\renewcommand{\arraystretch}{0.95}
\setlength{\aboverulesep}{1.7pt}
\setlength{\belowrulesep}{1.7pt}
\resizebox{\linewidth}{!}{%
\begin{tabular}{@{}llcccccccc@{}}
\toprule
Model & NFE & Valid $\uparrow$ & $|\Delta E|\downarrow$ & $\Delta S\downarrow$ & Conv. $\uparrow$ & S.U.N. $\uparrow$ & M.S.U.N. $\uparrow$ & $E_{\rm hull}\downarrow$ & $E_f\downarrow$ \\
\midrule
\multicolumn{10}{l}{\emph{Trained on MP-20}} \\
\midrule
MatterGen & 2000 & \idmetric{83.86}{0.52} & \idmetric{0.024}{0.001} & \idmetric{0.252}{0.007} & \idmetric{97.50}{0.22} & \idmetric{0.14}{0.05} & \idmetric{\textbf{15.70}}{0.51} & \idmetric{0.189}{0.003} & \idmetric{-0.767}{0.012} \\
DiffCSP++ & 1000 & \idmetric{83.48}{0.53} & \idmetric{0.057}{0.002} & \idmetric{0.316}{0.012} & \idmetric{91.90}{0.39} & \idmetric{0.18}{0.06} & \idmetric{5.44}{0.32} & \idmetric{0.402}{0.006} & \idmetric{-0.504}{0.012} \\
ADiT & 250 & \idmetric{88.22}{0.46} & \idmetric{0.316}{0.009} & \idmetric{0.435}{0.011} & \idmetric{98.62}{0.16} & \idmetric{0.00}{0.00} & \idmetric{0.78}{0.12} & \idmetric{0.517}{0.008} & \idmetric{-0.511}{0.015} \\
FlowMM & 250 & \idmetric{81.90}{0.54} & \idmetric{0.323}{0.006} & \idmetric{0.980}{0.012} & \idmetric{95.50}{0.29} & \idmetric{0.06}{0.03} & \idmetric{1.56}{0.18} & \idmetric{0.530}{0.008} & \idmetric{-0.392}{0.013} \\
CrystalFlow & 100 & \idmetric{81.86}{0.54} & \idmetric{0.816}{0.011} & \idmetric{1.285}{0.011} & \idmetric{95.62}{0.29} & \idmetric{0.00}{0.00} & \idmetric{0.48}{0.10} & \idmetric{0.971}{0.010} & \idmetric{0.073}{0.014} \\
OMatG (ODE) & 298 & \idmetric{87.70}{0.90} & \idmetric{0.105}{0.004} & \idmetric{0.300}{0.020} & \idmetric{98.50}{0.40} & \idmetric{0.10}{0.06} & \idmetric{3.90}{0.17} & \idmetric{0.245}{0.005} & \idmetric{-0.753}{0.023} \\
OMatG (SDE) & 1440 & \idmetric{83.70}{0.10} & \idmetric{0.272}{0.012} & \idmetric{0.820}{0.030} & \idmetric{95.70}{0.70} & \idmetric{0.00}{0.00} & \idmetric{1.88}{0.20} & \idmetric{0.494}{0.006} & \idmetric{-0.456}{0.008} \\
Crystalite & 299 & \idmetric{82.40}{0.30} & \idmetric{\underline{0.021}}{0.002} & \idmetric{0.190}{0.010} & \idmetric{97.30}{0.50} & \idmetric{\textbf{0.80}}{0.34} & \idmetric{11.68}{0.76} & \idmetric{0.221}{0.001} & \idmetric{-0.757}{0.007} \\
MiAD & 2000 & \idmetric{84.70}{0.70} & \idmetric{0.026}{0.001} & \idmetric{0.160}{0.010} & \idmetric{\textbf{99.20}}{0.30} & \idmetric{0.14}{0.03} & \idmetric{13.16}{0.18} & \idmetric{\textbf{0.129}}{0.003} & \idmetric{-0.863}{0.019} \\
\midrule
\textbf{OCFlow (ours)} & 1000 & \idmetric{\textbf{90.10}}{1.30} & \idmetric{\textbf{0.012}}{0.001} & \idmetric{\textbf{0.070}}{0.010} & \idmetric{98.20}{0.20} & \idmetric{\underline{0.70}}{0.29} & \idmetric{\underline{14.30}}{1.18} & \idmetric{\underline{0.151}}{0.007} & \idmetric{\textbf{-1.150}}{0.007} \\
\textbf{OCFlow (ours)} & 100 & \idmetric{\underline{88.90}}{0.10} & \idmetric{0.022}{0.001} & \idmetric{\underline{0.130}}{0.000} & \idmetric{\underline{98.90}}{0.40} & \idmetric{0.38}{0.07} & \idmetric{12.32}{0.42} & \idmetric{0.203}{0.005} & \idmetric{\underline{-1.139}}{0.012} \\
\textbf{OCFlow (ours)} & 10 & \idmetric{87.20}{0.60} & \idmetric{0.137}{0.001} & \idmetric{0.460}{0.010} & \idmetric{97.60}{1.00} & \idmetric{0.10}{0.00} & \idmetric{5.40}{0.80} & \idmetric{0.363}{0.008} & \idmetric{-0.976}{0.057} \\
\midrule
\multicolumn{10}{l}{\emph{Trained on MPTS-52}} \\
\midrule
MatterGen & 2000 & \idmetric{72.10}{0.63} & \idmetric{\underline{0.047}}{0.001} & \idmetric{0.533}{0.016} & \idmetric{83.90}{0.52} & \idmetric{0.06}{0.03} & \idmetric{\textbf{9.50}}{0.41} & \idmetric{0.278}{0.004} & \idmetric{-0.603}{0.011} \\
DiffCSP++ & 1000 & \idmetric{77.62}{0.59} & \idmetric{0.111}{0.004} & \idmetric{0.486}{0.015} & \idmetric{80.60}{0.56} & \idmetric{\underline{0.16}}{0.06} & \idmetric{2.86}{0.24} & \idmetric{0.614}{0.008} & \idmetric{-0.272}{0.012} \\
FlowMM & 250 & \idmetric{69.58}{0.65} & \idmetric{0.447}{0.005} & \idmetric{1.335}{0.012} & \idmetric{84.34}{0.51} & \idmetric{0.06}{0.03} & \idmetric{0.50}{0.10} & \idmetric{0.732}{0.020} & \idmetric{-0.192}{0.023} \\
CrystalFlow & 100 & \idmetric{72.34}{0.63} & \idmetric{1.480}{0.017} & \idmetric{1.735}{0.012} & \idmetric{84.84}{0.51} & \idmetric{0.00}{0.00} & \idmetric{0.02}{0.02} & \idmetric{1.623}{0.019} & \idmetric{0.848}{0.023} \\
\midrule
\textbf{OCFlow (ours)} & 1000 & \idmetric{\underline{81.90}}{1.20} & \idmetric{\textbf{0.044}}{0.008} & \idmetric{\textbf{0.290}}{0.040} & \idmetric{\underline{89.50}}{2.20} & \idmetric{\textbf{0.20}}{0.07} & \idmetric{\underline{7.60}}{0.00} & \idmetric{\textbf{0.215}}{0.007} & \idmetric{\underline{-1.204}}{0.036} \\
\textbf{OCFlow (ours)} & 100 & \idmetric{\textbf{82.10}}{0.10} & \idmetric{\underline{0.047}}{0.006} & \idmetric{\underline{0.360}}{0.040} & \idmetric{\textbf{94.00}}{1.10} & \idmetric{0.04}{0.03} & \idmetric{6.52}{0.16} & \idmetric{\underline{0.235}}{0.006} & \idmetric{\textbf{-1.206}}{0.021} \\
\textbf{OCFlow (ours)} & 10 & \idmetric{79.40}{0.50} & \idmetric{0.244}{0.010} & \idmetric{0.910}{0.030} & \idmetric{84.60}{1.60} & \idmetric{0.10}{0.04} & \idmetric{1.40}{0.14} & \idmetric{0.476}{0.004} & \idmetric{-0.941}{0.007} \\
\bottomrule
\end{tabular}%
}
\end{table}

We first report the performance on in-distribution generation in Table~\ref{tab:indist}. OCFlow combines high joint validity with low formation energy and small changes during relaxation on both datasets.
At 100 NFEs, it already achieves lower $E_f$ and $\Delta S$ than every baseline at its original sampling budget. Increasing the budget to 1,000 NFEs further reduces the relaxation displacement and raises the M.S.U.N.\ yield.
On MP-20, MiAD achieves a lower $E_{\rm hull}$ and MatterGen a higher M.S.U.N.\ rate at 2,000 NFEs, however, OCFlow achieves the lowest $E_f$ and $\Delta S$ with half of their sampling budget.

More importantly, OCFlow largely retains this performance in the few-step regime.
Even at only 10 NFEs, its joint validity and convergence rate remain comparable to the state-of-the art baselines using substantially larger sampling budgets.
At this budget, OCFlow also requires substantially smaller energy and structural changes during relaxation than most of the baselines, while MiAD produces no valid structures. We provide additional details in Table~\ref{tab:sweep-id}.

\subsection{Out-of-distribution Generation}
\label{sec:ood}

\begin{table}[t]
\centering
\tiny
\newcommand{\oodmetric}[2]{\mbox{#1\hspace{0.5pt}\scalebox{0.6}{\normalfont(#2)}}}
\caption{
\textbf{OOD generation on MP-20 and MPTS-52.}
The number of atoms is sampled from the distributions described in Section~\ref{sec:setup}.
All other settings and notation are as in Table~\ref{tab:indist}, with further details in Appendix~\ref{sec:addi_sampling}.
}
\label{tab:ood}
\setlength{\tabcolsep}{2.2pt}
\renewcommand{\arraystretch}{0.9}
\resizebox{\linewidth}{!}{%
\begin{tabular}{@{}llccccccc@{}}
\toprule
Model & NFE & Valid $\uparrow$ & $|\Delta E|\downarrow$ & $\Delta S\downarrow$ & Conv. $\uparrow$ & M.S.U.N. $\uparrow$ & $E_{\rm hull}\downarrow$ & $E_f\downarrow$ \\
\midrule
\multicolumn{9}{l}{\emph{Trained on MP-20}} \\
\midrule
MatterGen & 2000 & \oodmetric{66.08}{0.67} & \oodmetric{\textbf{0.068}}{0.001} & \oodmetric{0.593}{0.007} & \oodmetric{91.90}{0.39} & \oodmetric{2.64}{0.23} & \oodmetric{\underline{0.257}}{0.002} & \oodmetric{-1.514}{0.010} \\
DiffCSP++ & 1000 & \oodmetric{15.26}{0.51} & \oodmetric{1.057}{0.007} & \oodmetric{1.653}{0.008} & \oodmetric{76.20}{0.60} & \oodmetric{0.00}{0.00} & \oodmetric{1.116}{0.006} & \oodmetric{-0.580}{0.008} \\
ADiT & 250 & \oodmetric{54.28}{0.70} & \oodmetric{2.553}{0.045} & \oodmetric{2.095}{0.021} & \oodmetric{63.00}{0.67} & \oodmetric{0.00}{0.00} & \oodmetric{1.238}{0.015} & \oodmetric{-0.023}{0.031} \\
FlowMM & 250 & \oodmetric{17.66}{0.54} & \oodmetric{15.437}{0.215} & \oodmetric{3.392}{0.020} & \oodmetric{69.04}{0.65} & \oodmetric{0.00}{0.00} & \oodmetric{2.591}{0.088} & \oodmetric{1.168}{0.130} \\
CrystalFlow & 100 & \oodmetric{40.98}{0.70} & \oodmetric{4.209}{0.101} & \oodmetric{2.168}{0.013} & \oodmetric{70.24}{0.65} & \oodmetric{0.00}{0.00} & \oodmetric{1.494}{0.025} & \oodmetric{0.373}{0.040} \\
OMatG (ODE) & 298 & \oodmetric{71.80}{0.90} & \oodmetric{0.579}{0.015} & \oodmetric{1.430}{0.020} & \oodmetric{86.10}{1.10} & \oodmetric{0.20}{0.07} & \oodmetric{0.715}{0.011} & \oodmetric{-0.861}{0.019} \\
OMatG (SDE) & 1442 & \oodmetric{51.50}{2.10} & \oodmetric{1.140}{0.043} & \oodmetric{1.590}{0.020} & \oodmetric{78.40}{1.30} & \oodmetric{0.20}{0.10} & \oodmetric{0.960}{0.037} & \oodmetric{-0.316}{0.038} \\
Crystalite & 299 & \oodmetric{72.40}{0.60} & \oodmetric{1.053}{0.047} & \oodmetric{1.740}{0.020} & \oodmetric{77.80}{1.30} & \oodmetric{0.08}{0.06} & \oodmetric{1.004}{0.018} & \oodmetric{0.450}{0.035} \\
\midrule
\textbf{OCFlow (ours)} & 1000 & \oodmetric{\underline{80.60}}{0.60} & \oodmetric{\underline{0.086}}{0.003} & \oodmetric{\textbf{0.460}}{0.010} & \oodmetric{\textbf{96.20}}{0.80} & \oodmetric{\textbf{6.90}}{0.92} & \oodmetric{\textbf{0.252}}{0.004} & \oodmetric{\textbf{-1.831}}{0.004} \\
\textbf{OCFlow (ours)} & 100 & \oodmetric{\textbf{80.90}}{0.30} & \oodmetric{0.096}{0.003} & \oodmetric{\underline{0.490}}{0.010} & \oodmetric{\underline{95.60}}{0.70} & \oodmetric{\underline{5.62}}{0.79} & \oodmetric{0.258}{0.003} & \oodmetric{\underline{-1.822}}{0.017} \\
\textbf{OCFlow (ours)} & 10 & \oodmetric{78.80}{1.60} & \oodmetric{0.329}{0.004} & \oodmetric{0.970}{0.030} & \oodmetric{86.20}{0.10} & \oodmetric{0.20}{0.10} & \oodmetric{0.520}{0.005} & \oodmetric{-1.274}{0.006} \\
\midrule
\multicolumn{9}{l}{\emph{Trained on MPTS-52}} \\
\midrule
MatterGen & 2000 & \oodmetric{57.00}{0.90} & \oodmetric{0.188}{0.002} & \oodmetric{1.586}{0.011} & \oodmetric{19.33}{0.72} & \oodmetric{0.77}{0.16} & \oodmetric{0.488}{0.005} & \oodmetric{-0.774}{0.012} \\
DiffCSP++ & 1000 & \oodmetric{19.33}{0.72} & \oodmetric{0.748}{0.009} & \oodmetric{1.638}{0.016} & \oodmetric{10.55}{0.56} & \oodmetric{0.00}{0.00} & \oodmetric{1.054}{0.005} & \oodmetric{-0.378}{0.011} \\
FlowMM & 250 & \oodmetric{13.37}{0.62} & \oodmetric{8.331}{0.128} & \oodmetric{2.950}{0.024} & \oodmetric{24.03}{0.78} & \oodmetric{0.00}{0.00} & \oodmetric{3.343}{0.224} & \oodmetric{2.128}{0.499} \\
CrystalFlow & 100 & \oodmetric{\textbf{62.40}}{0.88} & \oodmetric{2.763}{0.053} & \oodmetric{2.261}{0.019} & \oodmetric{31.97}{0.85} & \oodmetric{0.00}{0.00} & \oodmetric{1.434}{0.029} & \oodmetric{0.500}{0.045} \\
\midrule
\textbf{OCFlow (ours)} & 1000 & \oodmetric{59.40}{1.50} & \oodmetric{\textbf{0.078}}{0.003} & \oodmetric{\textbf{0.820}}{0.030} & \oodmetric{\textbf{66.00}}{3.40} & \oodmetric{\textbf{3.30}}{0.21} & \oodmetric{\textbf{0.258}}{0.003} & \oodmetric{\underline{-1.348}}{0.019} \\
\textbf{OCFlow (ours)} & 100 & \oodmetric{\underline{60.00}}{1.50} & \oodmetric{\underline{0.089}}{0.003} & \oodmetric{\underline{0.900}}{0.020} & \oodmetric{\underline{59.00}}{2.20} & \oodmetric{\underline{2.12}}{0.65} & \oodmetric{\underline{0.269}}{0.005} & \oodmetric{\textbf{-1.349}}{0.018} \\
\textbf{OCFlow (ours)} & 10 & \oodmetric{54.90}{1.70} & \oodmetric{0.361}{0.005} & \oodmetric{1.500}{0.020} & \oodmetric{20.80}{1.80} & \oodmetric{0.00}{0.00} & \oodmetric{0.553}{0.012} & \oodmetric{-0.906}{0.044} \\
\bottomrule
\end{tabular}%
}
\end{table}

We next evaluate extrapolation to structures with atom counts beyond the training distribution in Table~\ref{tab:ood}.
Moving beyond the training range causes substantial degradation for most baselines, particularly in joint validity and the structural changes required during relaxation.
In contrast, OCFlow consistently shows strong performance across OOD settings on both benchmarks. At 100 NFEs, it achieves lower formation energy and smaller relaxation displacement than every baseline on both datasets, including those using much larger sampling budgets.
On MP-20 OOD, it also achieves the highest joint validity, while CrystalFlow exhibits higher validity on MPTS-52 OOD. However, note that OCFlow generates structures with markedly lower energies and smaller relaxation changes, which shows exceptional sample stability compared to other baselines.

The advantage becomes particularly evident in the few-step regime.
With only 10 NFEs, OCFlow still achieves 78.8\% validity on MP-20 OOD and has a smaller $\Delta S$ than every baseline except MatterGen at 2,000 NFEs.
On the more challenging MPTS-52 OOD setting, OCFlow achieves lower $E_f$ and $\Delta S$ than every baseline at its original budget, even with 10 NFEs.
Overall, these results extend the few-step robustness observed in Section~\ref{sec:indist} to substantially larger out-of-distribution systems.

\subsection{Few-step Robustness and Stability}
\label{sec:ablation_fewstep}
\begin{figure}[t]
\centering
\includegraphics[width=\linewidth,height=0.35\textheight,keepaspectratio]{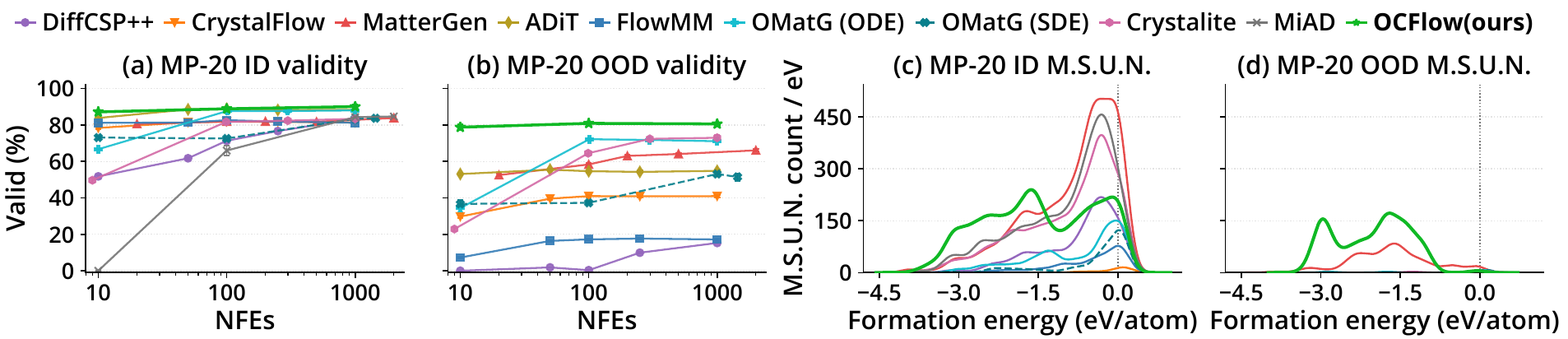}
\vspace{-0.5cm}
\caption{
\textbf{Few-step robustness on MP-20.}
(a,~b) Joint structural and compositional validity across NFE budgets in ID and OOD generations.
(c,~d) Formation-energy distributions of M.S.U.N.\ structures.
Baselines use the reference budgets in Tables~\ref{tab:indist} and~\ref{tab:ood}, and OCFlow uses 100 NFEs.
We estimate the distributions using Gaussian kernels with a common bandwidth of 0.15~eV/atom, scaling each curve so that its area equals the number of M.S.U.N.\ structures among 5,000 generated structures.
}
\label{fig:fewstep-analysis}
\end{figure}

We examine how generation quality varies with the NFE budget on MP-20 in Figure~\ref{fig:fewstep-analysis}~(a,~b), which show that OCFlow achieves high validity in ID generation with few NFEs and improves modestly as the budget increases.
The gap to the baselines becomes more pronounced in OOD generation, where OCFlow maintains high validity across the NFE range while several baselines degrade substantially at smaller sampling budgets.
The formation-energy distributions of M.S.U.N. candidates in Figure~\ref{fig:fewstep-analysis}~(c,~d) further show that OCFlow produces a substantial population of low-energy candidates in both ID and OOD settings.
The advantage is particularly clear in OOD generation, consistent with the higher M.S.U.N.\ yields in Table~\ref{tab:ood}, indicating that OCFlow's robustness at low NFE budgets extends beyond validity to the energetic quality of the generated structures.

\begin{figure}[t]
\centering
\vspace{-0.5cm}
\includegraphics[width=\linewidth]{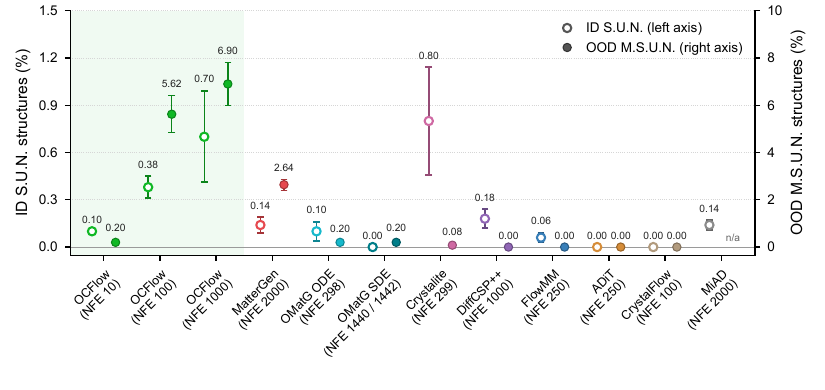}
\vspace{-1.2cm}
\caption{
\textbf{Hull-based stability on MP-20.}
Open and filled markers show ID S.U.N.\ and OOD M.S.U.N., respectively, on each axis.
For both OCFlow and baselines, We follow the settings from Tables~\ref{tab:indist} and~\ref{tab:ood}.
Rates are evaluated before relaxation, with error bars indicate standard deviations over three runs.
Paired labels give ID/OOD NFEs, and \texttt{n/a} denotes an unavailable setting.
}
\label{fig:sun-msun}
\vspace{-0.6cm}
\end{figure}

Formation energy compares a structure with elemental reference states, whereas energy above the hull is measured relative to competing phases~\citep{matbench}.
Figure~\ref{fig:sun-msun} shows that OCFlow's OOD advantage extends to metastable candidate yield under hull-based evaluation~\citep{betala2025lemat}, with its M.S.U.N.\ rate at 100 NFEs more than twice that of MatterGen at 2,000 NFEs.
Although strict S.U.N.\ candidates remain rare in ID, where Crystalite achieves the highest rate at its reference budget, OCFlow's higher OOD M.S.U.N.\ rate indicates a greater yield of unique and novel metastable candidates within 0.1~eV/atom above the hull.
We note that no model produced strict S.U.N.\ candidates in the OOD evaluation, therefore we report M.S.U.N.\ to compare the yields of unique and novel metastable structures.

\textbf{Effect of Optimal Coupling in Few-step Generation.}
Tables~\ref{tab:ablation-ot-id} and ~\ref{tab:ablation-ot-ood} compare independently trained CFM, Fractional OC, and OCFlow models under the same training recipe.
Fractional OC applies OMatG-style matching to our backbone, while sampling hyperparameters are tuned independently for each method, dataset, generation regime, and NFE budget (see Appendix~\ref{sec:appendix-inference}).

OCFlow reduces $|\Delta E|$ and $E_{\rm hull}$ relative to CFM in all 12 settings and achieves the smallest $\Delta S$ among the three methods throughout.
It also improves M.S.U.N.\ over CFM in 11 settings, with all methods yielding zero M.S.U.N.\ candidates in the remaining setting.
The additional benefit over fractional OC is especially clear on MPTS-52 OOD, where OCFlow produces about 2.5 times as many M.S.U.N.\ candidates at 100 NFEs. This improvement highlights the benefit of translation alignment and the data-cell metric beyond fractional coordinate matching.
Appendices~\ref{sec:addi_eval} and~\ref{sec:structure-gallery} provide the corresponding path and structure comparisons.

\section{Related Work}
\label{sec:rel_work}

\textbf{Joint Diffusion Models for Crystal Generation.}
Early \textit{de novo} crystal generators adapt variational and diffusion-based models to periodic structures.
CDVAE~\citep{xie2022crystal} combines a periodic-graph variational encoder~\citep{gasteiger2020dimenetpp} with Langevin denoising, and DiffCSP~\citep{jiao2023crystal} jointly diffuses lattice parameters and fractional coordinates.
MatterGen~\citep{zeni2025mattergen} and UniMat~\citep{yang2024scalable} jointly model the lattice, coordinates, and species across broader chemical spaces.
ADiT~\citep{joshi2025all} generates molecules and crystals in a shared latent space using a diffusion transformer~\citep{peebles2023scalable}.
Crystalite~\citep{veljkovic2026crystalite} uses subatomic tokens and periodic pair geometry in transformer attention, while MiAD~\citep{okhotin2025miad} introduces mirage atoms that allow the atom count to change during generation.
Beyond diffusion, CrysBFN~\citep{wu2025periodic} extends Bayesian flow networks to periodic coordinates.

\begin{table}[t]
\vspace{-0.5cm}
\centering
\caption{
\textbf{Comparison of coordinate couplings.}
CFM uses index pairing (FlowMM and CrystalFlow), Frac.\ OC denotes the optional OMatG-style fractional OC~\citep{hollmer2025omatg}, and EquiFM denotes Equivariant Flow Matching~\citep{klein2023equivariant}.
Path length is the mean Cartesian RMSD of centered displacements in the data cell, evaluated with identical priors across methods and reported as (MP-20, MPTS-52); see Appendix~\ref{sec:addi_eval} for details.}
\label{tab:coupling-comparison}
\small
\setlength{\tabcolsep}{2pt}
\renewcommand{\arraystretch}{1.25}
\begin{tabular}{@{}lcccc@{}}
\toprule
\textbf{Method} & \textbf{CFM} & \textbf{Frac.\ OC} & \textbf{EquiFM} & \textbf{OCFlow (ours)} \\
\midrule
Translation & Mean removal & Post-match mean removal & Mean-free coordinates & Pre-match search \\
Rotation & Fixed by lattice & Fixed by lattice & Kabsch & Fixed by lattice \\
Periodic image & Fractional wrap & Fractional wrap & None & Nearest of 27 (Cartesian) \\
Matching cost & None & Fractional & Euclidean & Cartesian (data cell) \\
\midrule[0.3pt]
Path length (\AA) & (3.112, 3.684) & (1.751, 1.802) & - & \textbf{(1.379, 1.454)} \\
\bottomrule
\end{tabular}
\end{table}

\textbf{Symmetry-Aware Crystal Generation.}
DiffCSP++~\citep{diffcsp_pp} constrains coordinate denoising using space groups and Wyckoff positions~\citep{wyckoff1922analytical}.
Wyckoff Transformer~\citep{wyckoff_transformer} and CrystalFormer~\citep{cao2025space} generate symmetry-aware sequences, while SymmCD~\citep{levysymmcd} jointly generates asymmetric units and symmetry information. 

\textbf{Discrete Species Dynamics.}
MatterGen~\citep{zeni2025mattergen} models atomic species with discrete diffusion~\citep{austin2021structured} alongside continuous geometric variables.
Discrete flow formulations~\citep{campbell2024generative,gat2024discrete} define continuous-time categorical transitions, and OCFlow uses absorbing-mask discrete FM with an independent species time $s$ (see Section~\ref{sec:lattice_species}).

\textbf{Flow Matching and Optimal Couplings.}
Riemannian Flow Matching extends FM to manifolds through geometry-aware conditional vector fields~\citep{chen2024geometries}.
FlowMM~\citep{miller2024flowmm} and CrystalFlow~\citep{luo2024crystalflow} apply FM to lattice variables and periodic fractional coordinates.
Stochastic interpolants provide a common framework for deterministic flows and stochastic diffusions, with velocity and score fields learned through quadratic objectives~\citep{albergo2025interpolants}, and OMatG adapts this framework to periodic crystal generation~\citep{hollmer2025omatg}.
MCFlow~\citep{mcflow} uses independent time variables for atomic species and geometry, together with composition- and symmetry-aware atom ordering.
In Euclidean domains, Rectified Flow~\citep{liu2023flow} refines endpoint couplings through reflow, while minibatch OT-CFM~\citep{tong2024improving} and Multisample Flow Matching~\citep{pooladian2023multisample} construct \textit{inter-sample} couplings, hence, site correspondence within each crystal pair remains a separate problem.

Equivariant Flow Matching~\citep{klein2023equivariant} aligns non-periodic particle pairs through mean-centering, Hungarian assignment, and Kabsch rotation, using the aligned costs for minibatch OT.
Symmetry-aware transport is also used for molecular generation~\citep{song2023equifm}.
The fractional crystal representation removes the need for rotational alignment, while periodic translations affect both image selection and site assignment.
OMatG~\citep{hollmer2025omatg} offers an optional coupling based on fractional minimum-image distances followed by mean-velocity removal, which centers the chosen displacements without changing the assignment or its fractional matching metric.
Our OCFlow uses translation-aligned Cartesian OC, which searches the prior translation before site assignment and uses the data-cell Cartesian metric for both periodic image selection and matching cost.
Table~\ref{tab:coupling-comparison} compares these four choices, with details in Appendix~\ref{sec:coupling-comparison}.

\section{Conclusion}
We introduce OCFlow, an FM framework for \textit{de novo} crystal generation built on translation-aligned Cartesian OC.
We show that searching for a favorable prior translation before site assignment and using the data-cell Cartesian metric shorten coordinate training paths.
On MP-20 and MPTS-52, OCFlow retains high joint validity with only 10 NFEs while achieving lower formation energies than the baselines at their original sampling budgets.
These advantages extend to OOD systems larger than those seen during training.
Hull-based evaluation further demonstrates that these gains persist under a stricter stability criterion, although the absolute yield of stable, novel materials remains small.
Taken together, these results suggest that translation-aligned Cartesian OC provides a simple and effective approach to improving both sampling efficiency and reliability in crystal generation.

\textbf{Limitations and Outlook.}
While modest in our current experiments, the per-structure Hungarian assignment introduces additional computational overhead during training, and this cost may become more significant for substantially larger structures containing hundreds of atoms.
Improving the scalability of the assignment procedure through block-wise approximations or structure-aware matching schemes is therefore an important direction, particularly for extending OCFlow to larger and more complex crystalline systems such as metal-organic frameworks.

\section*{Acknowledgments}

This work was supported by Korean government grants from the National Research Foundation of Korea (NRF; RS-2021-NR05515, RS-2024-00336576, RS-2023-0022663, \mbox{RS-2025-02293161}, and \mbox{RS-2026-25605603}), the Institute for Information \& Communication Technology Planning \& Evaluation (IITP; RS-2022-II220264, RS-2024-00353131, and RS-2026-25505492), and the National IT Industry Promotion Agency (NIPA; RS-2026-25621677).
Samsung Electronics also supported this work. KISTI's National Supercomputing Center (\mbox{KSC-2026-CRE-0151}, \mbox{KSC-2026-CRE-0148}, \mbox{KSC-06-2026-CRE-10520}) and the Center for Advanced Computation at the Korea Institute for Advanced Study (KIAS) provided computing resources.
Youngwoo Cho has been supported by KIAS Individual Grant (\mbox{AP111701}) via the Center for Artificial Intelligence and Natural Sciences at Korea Institute for Advanced Study (KIAS).

\clearpage
\subsection*{AI use statement}
We used large language models for polishing the grammar and plotting our experimental results.

\subsection*{Reproducibility statement}
We describe the coupling construction and sampling procedure in Section~\ref{method}.
Appendix~\ref{sec:appendix-experimental} provides the training, inference, and baseline configurations, while Appendix~\ref{sec:reporting} details the evaluation protocol and Appendix~\ref{sec:fulltables} reports the complete results.

\subsection*{Ethics statement}
This work focuses on generative modeling for inorganic crystal structures and does not involve human subjects, personal data, or other sensitive information.
Accordingly, we do not identify any direct ethical concerns associated with the proposed methodology.

\bibliographystyle{iclr2027_conference}
\bibliography{reference}

\newpage
\appendix

\section{Experimental Details}
\label{sec:appendix-experimental}

\subsection{Training details}
We train with batches of 64 graphs, weight decay $10^{-8}$, gradient clipping at norm 5, and EMA decay $0.995$.
OCFlow results use the EMA-averaged weights.
The loss weights in Equation~\eqref{eq:total-loss} are $\lambda_\mathbf{X}:\lambda_\mathbf{L}:\lambda_S=100:2:1$ on both datasets.
We use the standard MP-20 split of \citet{xie2022crystal} and the chronological MPTS-52 split of \citet{baird2024matbench}.
MP-20 contains 45,229 structures, including 27,136 training structures, with at most 20 atoms per cell.
MPTS-52 contains 40,476 structures, including 27,380 training structures, with up to 52 atoms per cell.

For MP-20, we use a hybrid Muon/AdamW optimizer~\citep{muon} with learning rate $3\times10^{-4}$, Muon momentum 0.95, and five Newton-Schulz iterations.
For MPTS-52, we use schedule-free AdamW~\citep{adamw,schedule_free} with learning rate $2.5\times10^{-4}$.
The reported OCFlow results on both datasets use the checkpoint at iteration 450,000.
Structural time is sampled as $t=u^{0.9}$ with $u\sim U(0,1)$, while species time $s$ is drawn independently and uniformly from $[0,1]$.
All models are trained on a single NVIDIA B200 GPU.

\subsection{Sampling Details}
\label{sec:appendix-inference}
We integrate coordinates and lattice variables with Euler updates on a uniform time grid from $t=1$ to $0$, thus each step requires one network evaluation.
For the absorbing-mask species flow, every masked atom is unmasked independently with probability $\Delta s/s$ at each species step, and its label is drawn from the network's categorical prediction.
Here, $\Delta s>0$ is the decrease in species time, with $0<\Delta s\le s\le1$.
Following Section~\ref{sec:sampling} and ~\cite{miller2024flowmm}, we multiply the coordinate and lattice velocities by $c_{\mathbf{X}}(1+r_{\mathbf{X}}\tau)$ and $c_{\mathbf{L}}(1+r_{\mathbf{L}}\tau)$, respectively, where $\tau=1-t$ increases from zero at the prior to one at the data endpoint.
Species are unmasked over $K_S\le K$ steps, with sampling temperature varying linearly from $T_{\rm start}$ to $T_{\rm end}$.

For the CFM, Fractional OC, and OCFlow comparison in Tables~\ref{tab:ablation-ot-id} and ~\ref{tab:ablation-ot-ood}, we train each method independently under the same recipe and select its EMA checkpoint with the lowest validation loss.
We tune sampling hyperparameters independently for each method, dataset, generation regime, and NFE budget. For each dataset, regime, and budget, the three methods use the same three sampling seeds with a sampling batch size of 32 on both datasets.
Tables~\ref{tab:sampler-cfm} and~\ref{tab:sampler-oc} list the selected settings, reporting the final species temperature $T_{\rm end}$.
Fractional OC and OCFlow share the six settings in Table~\ref{tab:sampler-oc} and use the CFM settings in Table~\ref{tab:sampler-cfm} for all remaining conditions.
For the baseline models, We utilize the default sampling hyperparameters of their public implementations at the reported NFE budgets.

At 10 NFEs, a smaller velocity scale improves generation quality.
For a locally linear decaying mode, the explicit Euler stability condition permits a larger scale as the integration step decreases~\citep{hairer1996ode2}, motivating milder inference anti-annealing at low NFEs.
We select the scale empirically: applying the 100/1,000-NFE setting to 10-NFE sampling on MPTS-52 ID reduces validity from 79.40\% to 57.88\%.
The number of structures generated per run and the uncertainty conventions are described in Appendix~\ref{sec:addi_sampling}.

\subsection{Details of training baseline methods}

We evaluate DiffCSP++, MatterGen, FlowMM, CrystalFlow, ADiT, OMatG, Crystalite, and MiAD on MP-20, and the first four on MPTS-52.
On MP-20, we use official checkpoints for DiffCSP++, MatterGen, CrystalFlow, and ADiT, and retrain FlowMM with the default \texttt{abits\_params} configuration from its public release~\citep{miller2024flowmm}.
The four MPTS-52 baselines are retrained on the same chronological split as OCFlow, each on a single NVIDIA B200 GPU.
The configurations below list our retraining settings, with other options following the corresponding public releases.

We utilize publicly released MP-20 \textit{de novo} checkpoints for OMatG, Crystalite, and MiAD~\citep{hollmer2025omatg,veljkovic2026crystalite,okhotin2025miad}.
OMatG is evaluated with both ODE and SDE samplers. For samplers requiring multiple evaluations per step, we use the attainable NFEs closest to 10, 100, and 1,000.
For example, Crystalite requires $2s-1$ evaluations for $s$ Heun steps, giving 9, 99, and 999 NFEs.
MiAD is evaluated only in ID because its released MP-20 sampler operates on a fixed set of 25 atom positions, so it generates at most 25 atoms per structure and cannot cover the OOD range of 21-52 atoms.
Fractional OC in Tables~\ref{tab:ablation-ot-id} and ~\ref{tab:ablation-ot-ood} is a separate ablation on our backbone using OMatG-style fractional-coordinate matching.

\textbf{MatterGen on MPTS-52.} We retrain MatterGen from scratch using its default optimizer and noise schedule, with \texttt{accumulate\_grad\_batches}~$=32$ and validation and test batch size 16. We use the latest available checkpoint for sampling.

\textbf{DiffCSP++ on MPTS-52.} We use the \texttt{diffusion\_w\_type} configuration and train for 500 epochs at batch size 128, using Adam with learning rate $10^{-3}$, a cosine schedule with $\eta_{\min}=10^{-5}$, and zero weight decay. The checkpoint with the lowest validation loss is used for sampling.

\textbf{FlowMM on MPTS-52.} We use the \texttt{abits\_params} configuration and train for 1,000 epochs at batch size 64, using Adam with learning rate $3\times10^{-4}$ and zero weight decay. The learning rate follows a cosine schedule with $T_{\max}=1000$ and $\eta_{\min}=10^{-5}$.

\textbf{CrystalFlow on MPTS-52.} We use the \texttt{flow\_polar\_w\_type} configuration with \texttt{type\_encoding=table} and $\sigma_{\text{lattice-polar}}=0.1$. Training runs for 500 epochs at batch size 128, using Adam with learning rate $10^{-3}$, zero weight decay, and ReduceLROnPlateau with factor 0.6. Cost weights are $(\text{type},\text{coord},\text{lattice})=(10,10,1)$. The decoder has six layers of hidden width 512, 256 radial Fourier features, and eight Miller-index components.

\section{Additional Evaluation Details}
\label{sec:reporting}

\subsection{Experiment settings}
\label{sec:addi_sampling}
For the coupling comparison, we generate 5,000 structures per sampling run on MP-20 and 2,500 on MPTS-52. For each model and setting, we repeat sampling with three seeds using the same trained checkpoint and report the mean, with the standard deviation in parentheses. We follow the same procedure for the additional baselines. All sampling budgets are measured in NFEs.

For both datasets, ID atom counts are sampled from the empirical training distribution. For MP-20 OOD, we use the MPTS-52 training distribution restricted to $21\le N\le52$. For MPTS-52 OOD, atom counts are sampled uniformly over $53\le N\le70$. 
The energy distributions in Figure~\ref{fig:fewstep-analysis}(c,d) show the formation energies of M.S.U.N.\ structures before relaxation, using one sampling run of 5,000 structures per model and setting. We estimate the distributions using Gaussian kernels with a common bandwidth of $0.15$~eV/atom and scale each curve so that its area equals the number of M.S.U.N.\ structures in individual experiments.

\subsection{Evaluation metrics}
\label{sec:metric-details}

\textbf{Validity.}
A structure is structurally valid when all interatomic distances exceed 0.5~\AA{}, and compositionally valid when it passes the SMACT charge-neutrality check~\citep{davies2019smact}.
Valid is the fraction of generated structures satisfying both criteria.

\textbf{Relaxation quality.}
We relax generated structures with \texttt{MACE-MPA-0}~\citep{batatia2022mace,batatia2023foundation} for up to 500 steps, stopping when the mean force magnitude over atoms falls below $0.005~\mathrm{eV}/\text{\AA}$. For each sampling run, we report the median absolute energy change per atom $|\Delta E|$, the median minimum-image RMSD $\Delta S$, and Conv, the percentage of relaxations that converge within this budget. 
Smaller $|\Delta E|$ and $\Delta S$ indicate less adjustment during relaxation. For OMatG, Crystalite, and MiAD, we relax subsets of 1,000 generated structures per setting.

\textbf{Hull-based evaluation.}
We evaluate generated structures with LeMat-GenBench~\citep{betala2025lemat} using MACE-MP~\citep{batatia2023foundation}, UMA~\citep{wood2025uma}, and Orb-v3~\citep{rhodes2025orbv3}. We construct a self-consistent convex hull for each potential and average the resulting energies above hull, $E_{\rm hull}$, over the three potentials. Structures are classified as stable when $E_{\rm hull}\le0$ and metastable when $0<E_{\rm hull}\le0.1$~eV/atom. S.U.N.\ and M.S.U.N.\ denote the percentages of all generated structures that are unique, novel, and stable or metastable, respectively. We also report the mean formation energy $E_f$. All these metrics are evaluated on generated structures before relaxation.

A negative formation energy indicates that a structure has lower energy than the elemental reference mixture, although decomposition into other compounds may still be energetically favorable. Energy above hull accounts for these competing phases~\citep{matbench}, and we therefore report both formation energy and candidate yields based on hull stability.
The energy scales of inorganic metastability depend on the chemistry~\citep{sun2016metastability}. We adopt the $0.1$~eV/atom cutoff used by LeMat-GenBench~\citep{betala2025lemat} to define metastability in this benchmark. This threshold alone does not determine synthesizability.

\section{Additional Results}
\label{sec:fulltables}
This appendix provides the MP-20 NFE sweeps, coordinate-coupling ablations, post-relaxation stability results, runtime measurements, and examples of generated structures.

\subsection{Sampling-budget sweeps on MP-20}
\label{sec:sweeps}
Tables~\ref{tab:sweep-id} and~\ref{tab:sweep-ood} compare generation results over a wider range of NFE budgets. Several baselines maintain relatively high validity at low budgets but require large changes during relaxation and produce few M.S.U.N.\ candidates. At comparable few-step budgets, OCFlow combines high validity with smaller relaxation changes and higher M.S.U.N.\ rates. In OOD generation, for example, OCFlow at 100 NFEs produces more M.S.U.N.\ candidates than any baseline across the reported budgets.

\begin{table}[p]
\centering
\scriptsize
\newcommand{\swidmetric}[2]{\mbox{#1\hspace{0.5pt}\scalebox{0.6}{\normalfont(#2)}}}
\caption{\textbf{MP-20 ID results with sampling budget sweep.} We compare ID sampling performance of baselines across actual NFE budgets. Metric definitions, units, and relaxation procedures follow Table~\ref{tab:indist}. Uncertainty estimates in parentheses are described in Appendix~\ref{sec:addi_sampling}. -- denotes an unavailable result.}\label{tab:sweep-id}
\setlength{\tabcolsep}{1.8pt}
\renewcommand{\arraystretch}{1.03}
\resizebox{\linewidth}{!}{%
\begin{tabular}{@{}llcccccccc@{}}
\toprule
Model & NFE & Valid $\uparrow$ & $|\Delta E|\downarrow$ & $\Delta S\downarrow$ & Conv. $\uparrow$ & S.U.N. $\uparrow$ & M.S.U.N. $\uparrow$ & $E_{\rm hull}\downarrow$ & $E_f\downarrow$ \\
\midrule
\multirow{5}{*}{MatterGen} & 2000 & \swidmetric{83.86}{0.52} & \swidmetric{0.024}{0.001} & \swidmetric{0.252}{0.007} & \swidmetric{97.50}{0.22} & \swidmetric{0.14}{0.05} & \swidmetric{15.70}{0.51} & \swidmetric{0.189}{0.003} & \swidmetric{-0.767}{0.012} \\
 & 500 & \swidmetric{81.78}{0.55} & \swidmetric{0.036}{0.001} & \swidmetric{0.365}{0.008} & \swidmetric{96.64}{0.26} & \swidmetric{0.18}{0.06} & \swidmetric{11.98}{0.46} & \swidmetric{0.217}{0.003} & \swidmetric{-0.716}{0.011} \\
 & 200 & \swidmetric{81.96}{0.54} & \swidmetric{0.054}{0.002} & \swidmetric{0.504}{0.011} & \swidmetric{96.04}{0.27} & \swidmetric{0.16}{0.06} & \swidmetric{8.52}{0.39} & \swidmetric{0.258}{0.003} & \swidmetric{-0.683}{0.012} \\
 & 100 & \swidmetric{81.86}{0.54} & \swidmetric{0.080}{0.002} & \swidmetric{0.661}{0.013} & \swidmetric{96.14}{0.27} & \swidmetric{0.12}{0.05} & \swidmetric{6.62}{0.35} & \swidmetric{0.303}{0.004} & \swidmetric{-0.632}{0.011} \\
 & 20 & \swidmetric{80.62}{0.56} & \swidmetric{0.261}{0.005} & \swidmetric{1.094}{0.012} & \swidmetric{94.42}{0.33} & \swidmetric{0.02}{0.02} & \swidmetric{1.98}{0.20} & \swidmetric{0.544}{0.006} & \swidmetric{-0.479}{0.012} \\
\midrule[0.25pt]
\multirow{5}{*}{DiffCSP++} & 1000 & \swidmetric{83.48}{0.53} & \swidmetric{0.057}{0.002} & \swidmetric{0.316}{0.012} & \swidmetric{91.90}{0.39} & \swidmetric{0.18}{0.06} & \swidmetric{5.44}{0.32} & \swidmetric{0.402}{0.006} & \swidmetric{-0.504}{0.012} \\
 & 250 & \swidmetric{76.68}{0.60} & \swidmetric{0.150}{0.007} & \swidmetric{0.627}{0.019} & \swidmetric{84.90}{0.51} & \swidmetric{0.08}{0.04} & \swidmetric{2.60}{0.23} & \swidmetric{0.681}{0.009} & \swidmetric{-0.261}{0.013} \\
 & 100 & \swidmetric{71.36}{0.64} & \swidmetric{0.215}{0.007} & \swidmetric{0.800}{0.020} & \swidmetric{84.22}{0.52} & \swidmetric{0.02}{0.02} & \swidmetric{1.14}{0.15} & \swidmetric{0.865}{0.012} & \swidmetric{0.125}{0.014} \\
 & 50 & \swidmetric{61.74}{0.69} & \swidmetric{0.935}{0.015} & \swidmetric{1.231}{0.025} & \swidmetric{66.78}{0.67} & \swidmetric{0.00}{0.00} & \swidmetric{0.06}{0.03} & \swidmetric{1.666}{0.023} & \swidmetric{1.295}{0.023} \\
 & 10 & \swidmetric{51.80}{0.71} & \swidmetric{5.262}{0.163} & \swidmetric{2.099}{0.037} & \swidmetric{50.18}{0.71} & \swidmetric{0.00}{0.00} & \swidmetric{0.00}{0.00} & \swidmetric{3.947}{0.137} & \swidmetric{3.514}{0.136} \\
\midrule[0.25pt]
\multirow{5}{*}{ADiT} & 1000 & \swidmetric{88.32}{0.45} & \swidmetric{0.340}{0.011} & \swidmetric{0.435}{0.009} & \swidmetric{98.36}{0.17} & \swidmetric{0.00}{0.00} & \swidmetric{0.46}{0.10} & \swidmetric{0.531}{0.008} & \swidmetric{-0.486}{0.015} \\
 & 250 & \swidmetric{88.22}{0.46} & \swidmetric{0.316}{0.009} & \swidmetric{0.435}{0.011} & \swidmetric{98.62}{0.16} & \swidmetric{0.00}{0.00} & \swidmetric{0.78}{0.12} & \swidmetric{0.517}{0.008} & \swidmetric{-0.511}{0.015} \\
 & 100 & \swidmetric{88.84}{0.45} & \swidmetric{0.318}{0.010} & \swidmetric{0.444}{0.012} & \swidmetric{98.72}{0.16} & \swidmetric{0.00}{0.00} & \swidmetric{0.80}{0.13} & \swidmetric{0.526}{0.008} & \swidmetric{-0.506}{0.015} \\
 & 50 & \swidmetric{88.56}{0.45} & \swidmetric{0.342}{0.011} & \swidmetric{0.486}{0.009} & \swidmetric{98.18}{0.19} & \swidmetric{0.00}{0.00} & \swidmetric{0.94}{0.14} & \swidmetric{0.538}{0.008} & \swidmetric{-0.504}{0.015} \\
 & 10 & \swidmetric{83.86}{0.52} & \swidmetric{0.781}{0.014} & \swidmetric{0.936}{0.009} & \swidmetric{97.56}{0.22} & \swidmetric{0.00}{0.00} & \swidmetric{0.68}{0.12} & \swidmetric{0.817}{0.011} & \swidmetric{-0.257}{0.018} \\
\midrule[0.25pt]
\multirow{5}{*}{FlowMM} & 1000 & \swidmetric{81.22}{0.55} & \swidmetric{0.322}{0.005} & \swidmetric{1.001}{0.012} & \swidmetric{95.96}{0.28} & \swidmetric{0.04}{0.03} & \swidmetric{2.08}{0.20} & \swidmetric{0.523}{0.012} & \swidmetric{-0.415}{0.016} \\
 & 250 & \swidmetric{81.90}{0.54} & \swidmetric{0.323}{0.006} & \swidmetric{0.980}{0.012} & \swidmetric{95.50}{0.29} & \swidmetric{0.06}{0.03} & \swidmetric{1.56}{0.18} & \swidmetric{0.530}{0.008} & \swidmetric{-0.392}{0.013} \\
 & 100 & \swidmetric{82.66}{0.54} & \swidmetric{0.333}{0.006} & \swidmetric{0.991}{0.012} & \swidmetric{95.44}{0.28} & \swidmetric{0.00}{0.00} & \swidmetric{2.06}{0.20} & \swidmetric{0.539}{0.015} & \swidmetric{-0.397}{0.019} \\
 & 50 & \swidmetric{81.34}{0.55} & \swidmetric{0.349}{0.006} & \swidmetric{1.021}{0.012} & \swidmetric{95.52}{0.28} & \swidmetric{0.02}{0.02} & \swidmetric{1.48}{0.17} & \swidmetric{0.564}{0.008} & \swidmetric{-0.388}{0.014} \\
 & 10 & \swidmetric{81.18}{0.55} & \swidmetric{0.530}{0.008} & \swidmetric{1.168}{0.011} & \swidmetric{94.64}{0.31} & \swidmetric{0.02}{0.02} & \swidmetric{0.80}{0.13} & \swidmetric{0.731}{0.011} & \swidmetric{-0.193}{0.015} \\
\midrule[0.25pt]
\multirow{5}{*}{CrystalFlow} & 1000 & \swidmetric{81.36}{0.55} & \swidmetric{0.828}{0.012} & \swidmetric{1.286}{0.010} & \swidmetric{95.74}{0.31} & \swidmetric{0.02}{0.02} & \swidmetric{0.46}{0.10} & \swidmetric{0.959}{0.010} & \swidmetric{0.061}{0.014} \\
 & 250 & \swidmetric{81.78}{0.55} & \swidmetric{0.848}{0.013} & \swidmetric{1.315}{0.012} & \swidmetric{95.56}{0.29} & \swidmetric{0.00}{0.00} & \swidmetric{0.24}{0.07} & \swidmetric{0.970}{0.010} & \swidmetric{0.060}{0.015} \\
 & 100 & \swidmetric{81.86}{0.54} & \swidmetric{0.816}{0.011} & \swidmetric{1.285}{0.011} & \swidmetric{95.62}{0.29} & \swidmetric{0.00}{0.00} & \swidmetric{0.48}{0.10} & \swidmetric{0.971}{0.010} & \swidmetric{0.073}{0.014} \\
 & 50 & \swidmetric{81.50}{0.55} & \swidmetric{0.835}{0.012} & \swidmetric{1.306}{0.011} & \swidmetric{95.94}{0.28} & \swidmetric{0.00}{0.00} & \swidmetric{0.34}{0.08} & \swidmetric{0.970}{0.010} & \swidmetric{0.075}{0.014} \\
 & 10 & \swidmetric{78.40}{0.58} & \swidmetric{0.967}{0.012} & \swidmetric{1.399}{0.009} & \swidmetric{95.04}{0.29} & \swidmetric{0.00}{0.00} & \swidmetric{0.16}{0.06} & \swidmetric{1.126}{0.010} & \swidmetric{0.229}{0.015} \\
\midrule[0.25pt]
\multirow{4}{*}{OMatG (ODE)} & 999 & \swidmetric{88.00}{0.90} & \swidmetric{0.065}{0.004} & \swidmetric{0.300}{0.020} & \swidmetric{96.90}{0.50} & \swidmetric{0.08}{0.06} & \swidmetric{5.82}{0.86} & \swidmetric{0.197}{0.020} & \swidmetric{-0.799}{0.030} \\
 & 298 & \swidmetric{87.70}{0.90} & \swidmetric{0.105}{0.004} & \swidmetric{0.300}{0.020} & \swidmetric{98.50}{0.40} & \swidmetric{0.10}{0.06} & \swidmetric{3.90}{0.17} & \swidmetric{0.245}{0.005} & \swidmetric{-0.753}{0.023} \\
 & 101 & \swidmetric{87.70}{1.30} & \swidmetric{1.007}{0.026} & \swidmetric{0.560}{0.010} & \swidmetric{98.60}{0.40} & \swidmetric{0.00}{0.00} & \swidmetric{0.20}{0.10} & \swidmetric{0.985}{0.027} & \swidmetric{0.014}{0.031} \\
 & 10 & \swidmetric{66.70}{0.40} & \swidmetric{10.350}{0.448} & \swidmetric{2.140}{0.030} & \swidmetric{82.70}{1.20} & \swidmetric{0.00}{0.00} & \swidmetric{0.04}{0.03} & \swidmetric{2.621}{0.098} & \swidmetric{1.803}{0.074} \\
\midrule[0.25pt]
\multirow{4}{*}{OMatG (SDE)} & 1440 & \swidmetric{83.70}{0.10} & \swidmetric{0.272}{0.012} & \swidmetric{0.820}{0.030} & \swidmetric{95.70}{0.70} & \swidmetric{0.00}{0.00} & \swidmetric{1.88}{0.20} & \swidmetric{0.494}{0.006} & \swidmetric{-0.456}{0.008} \\
 & 998 & \swidmetric{83.40}{0.70} & \swidmetric{0.318}{0.014} & \swidmetric{0.880}{0.030} & \swidmetric{96.50}{0.60} & \swidmetric{0.00}{0.00} & \swidmetric{1.00}{0.06} & \swidmetric{0.527}{0.016} & \swidmetric{-0.401}{0.022} \\
 & 100 & \swidmetric{72.60}{0.40} & \swidmetric{12.895}{0.453} & \swidmetric{2.050}{0.030} & \swidmetric{88.60}{1.00} & \swidmetric{0.00}{0.00} & \swidmetric{0.00}{0.00} & \swidmetric{2.658}{0.054} & \swidmetric{1.867}{0.116} \\
 & 10 & \swidmetric{73.10}{0.60} & \swidmetric{14.318}{0.498} & \swidmetric{2.140}{0.030} & \swidmetric{84.00}{1.10} & \swidmetric{0.00}{0.00} & \swidmetric{0.02}{0.01} & \swidmetric{2.346}{0.330} & \swidmetric{1.665}{0.154} \\
\midrule[0.25pt]
\multirow{4}{*}{Crystalite} & 999 & \swidmetric{83.40}{0.70} & \swidmetric{0.016}{0.002} & \swidmetric{0.150}{0.010} & \swidmetric{98.80}{0.30} & \swidmetric{0.74}{0.24} & \swidmetric{12.70}{0.17} & \swidmetric{0.202}{0.002} & \swidmetric{-0.794}{0.007} \\
 & 299 & \swidmetric{82.40}{0.30} & \swidmetric{0.021}{0.002} & \swidmetric{0.190}{0.010} & \swidmetric{97.30}{0.50} & \swidmetric{0.80}{0.34} & \swidmetric{11.68}{0.76} & \swidmetric{0.221}{0.001} & \swidmetric{-0.757}{0.007} \\
 & 99 & \swidmetric{81.70}{0.70} & \swidmetric{0.030}{0.003} & \swidmetric{0.220}{0.020} & \swidmetric{97.90}{0.50} & \swidmetric{0.90}{0.30} & \swidmetric{11.60}{0.35} & \swidmetric{0.266}{0.009} & \swidmetric{-0.704}{0.009} \\
 & 9 & \swidmetric{49.70}{1.50} & \swidmetric{7.003}{0.466} & \swidmetric{3.020}{0.050} & \swidmetric{65.00}{1.50} & \swidmetric{0.00}{0.00} & \swidmetric{0.04}{0.03} & \swidmetric{7.658}{0.751} & \swidmetric{6.816}{0.700} \\
\midrule[0.25pt]
\multirow{4}{*}{MiAD} & 2000 & \swidmetric{84.70}{0.70} & \swidmetric{0.026}{0.001} & \swidmetric{0.160}{0.010} & \swidmetric{99.20}{0.30} & \swidmetric{0.14}{0.03} & \swidmetric{13.16}{0.18} & \swidmetric{0.129}{0.003} & \swidmetric{-0.863}{0.019} \\
 & 1000 & \swidmetric{84.30}{1.70} & \swidmetric{0.029}{0.001} & \swidmetric{0.170}{0.010} & \swidmetric{98.10}{0.40} & \swidmetric{0.30}{0.00} & \swidmetric{12.86}{0.18} & \swidmetric{0.139}{0.000} & \swidmetric{-0.820}{0.002} \\
 & 100 & \swidmetric{66.00}{2.60} & \swidmetric{0.151}{0.011} & \swidmetric{0.610}{0.030} & \swidmetric{86.10}{1.10} & \swidmetric{0.30}{0.18} & \swidmetric{5.82}{0.16} & \swidmetric{0.446}{0.018} & \swidmetric{-0.491}{0.061} \\
 & 10 & \swidmetric{0.00}{0.00} & -- & -- & -- & -- & -- & -- & -- \\
\midrule[0.25pt]
\multirow{3}{*}{\textbf{OCFlow (ours)}} & 1000 & \swidmetric{90.10}{1.30} & \swidmetric{0.012}{0.001} & \swidmetric{0.070}{0.010} & \swidmetric{98.20}{0.20} & \swidmetric{0.70}{0.29} & \swidmetric{14.30}{1.18} & \swidmetric{0.151}{0.007} & \swidmetric{-1.150}{0.007} \\
 & 100 & \swidmetric{88.90}{0.10} & \swidmetric{0.022}{0.001} & \swidmetric{0.130}{0.000} & \swidmetric{98.90}{0.40} & \swidmetric{0.38}{0.07} & \swidmetric{12.32}{0.42} & \swidmetric{0.203}{0.005} & \swidmetric{-1.139}{0.012} \\
 & 10 & \swidmetric{87.20}{0.60} & \swidmetric{0.137}{0.001} & \swidmetric{0.460}{0.010} & \swidmetric{97.60}{1.00} & \swidmetric{0.10}{0.00} & \swidmetric{5.40}{0.80} & \swidmetric{0.363}{0.008} & \swidmetric{-0.976}{0.057} \\
\bottomrule
\end{tabular}%
}
\end{table}

\begin{table}[p]
\centering
\tiny
\newcommand{\swodmetric}[2]{\mbox{#1\hspace{0.5pt}\scalebox{0.6}{\normalfont(#2)}}}
\caption{\textbf{MP-20 OOD results with sampling budget sweep.} We compare OOD sampling performance of baselines across actual NFE budgets. Metric definitions, units, and relaxation procedures follow Table~\ref{tab:indist}. Energy and hull evaluations cover 21--52 atoms for all baselines. Uncertainty estimates in parentheses are described in Appendix~\ref{sec:addi_sampling}. -- denotes an unavailable result.}\label{tab:sweep-ood}
\setlength{\tabcolsep}{1.8pt}
\renewcommand{\arraystretch}{0.95}
\resizebox{\linewidth}{!}{%
\begin{tabular}{@{}llccccccc@{}}
\toprule
Model & NFE & Valid $\uparrow$ & $|\Delta E|\downarrow$ & $\Delta S\downarrow$ & Conv. $\uparrow$ & M.S.U.N. $\uparrow$ & $E_{\rm hull}\downarrow$ & $E_f\downarrow$ \\
\midrule
\multirow{5}{*}{MatterGen} & 2000 & \swodmetric{66.08}{0.67} & \swodmetric{0.068}{0.001} & \swodmetric{0.593}{0.007} & \swodmetric{91.90}{0.39} & \swodmetric{2.64}{0.23} & \swodmetric{0.257}{0.002} & \swodmetric{-1.514}{0.010} \\
 & 500 & \swodmetric{64.10}{0.68} & \swodmetric{0.111}{0.001} & \swodmetric{0.863}{0.008} & \swodmetric{88.16}{0.46} & \swodmetric{0.68}{0.12} & \swodmetric{0.318}{0.002} & \swodmetric{-1.422}{0.010} \\
 & 200 & \swodmetric{63.04}{0.68} & \swodmetric{0.178}{0.002} & \swodmetric{1.083}{0.008} & \swodmetric{86.34}{0.49} & \swodmetric{0.24}{0.07} & \swodmetric{0.400}{0.002} & \swodmetric{-1.332}{0.010} \\
 & 100 & \swodmetric{58.36}{0.70} & \swodmetric{0.257}{0.002} & \swodmetric{1.254}{0.008} & \swodmetric{83.30}{0.53} & \swodmetric{0.04}{0.03} & \swodmetric{0.493}{0.003} & \swodmetric{-1.227}{0.010} \\
 & 20 & \swodmetric{52.52}{0.71} & \swodmetric{0.646}{0.005} & \swodmetric{1.616}{0.007} & \swodmetric{75.80}{0.61} & \swodmetric{0.00}{0.00} & \swodmetric{0.894}{0.005} & \swodmetric{-0.814}{0.010} \\
\midrule[0.25pt]
\multirow{5}{*}{DiffCSP++} & 1000 & \swodmetric{15.26}{0.51} & \swodmetric{1.057}{0.007} & \swodmetric{1.653}{0.008} & \swodmetric{76.20}{0.60} & \swodmetric{0.00}{0.00} & \swodmetric{1.116}{0.006} & \swodmetric{-0.580}{0.008} \\
 & 250 & \swodmetric{9.92}{0.42} & \swodmetric{1.533}{0.008} & \swodmetric{2.042}{0.009} & \swodmetric{52.96}{0.71} & \swodmetric{0.00}{0.00} & \swodmetric{1.412}{0.011} & \swodmetric{0.044}{0.010} \\
 & 100 & \swodmetric{0.32}{0.08} & \swodmetric{1.864}{0.011} & \swodmetric{2.276}{0.009} & \swodmetric{48.24}{0.71} & \swodmetric{0.00}{0.00} & \swodmetric{2.065}{0.014} & \swodmetric{0.521}{0.017} \\
 & 50 & \swodmetric{1.84}{0.19} & \swodmetric{3.791}{0.042} & \swodmetric{2.850}{0.014} & \swodmetric{20.66}{0.57} & \swodmetric{0.00}{0.00} & \swodmetric{3.340}{0.043} & \swodmetric{2.806}{0.043} \\
 & 10 & \swodmetric{0.00}{0.00} & \swodmetric{29.500}{0.387} & \swodmetric{3.768}{0.022} & \swodmetric{18.60}{0.55} & -- & -- & -- \\
\midrule[0.25pt]
\multirow{5}{*}{ADiT} & 1000 & \swodmetric{54.82}{0.70} & \swodmetric{2.921}{0.072} & \swodmetric{2.108}{0.023} & \swodmetric{62.32}{0.70} & \swodmetric{0.00}{0.00} & \swodmetric{1.230}{0.016} & \swodmetric{-0.036}{0.033} \\
 & 250 & \swodmetric{54.28}{0.70} & \swodmetric{2.553}{0.045} & \swodmetric{2.095}{0.021} & \swodmetric{63.00}{0.67} & \swodmetric{0.00}{0.00} & \swodmetric{1.238}{0.015} & \swodmetric{-0.023}{0.031} \\
 & 100 & \swodmetric{54.64}{0.70} & \swodmetric{2.401}{0.044} & \swodmetric{2.027}{0.019} & \swodmetric{62.24}{0.68} & \swodmetric{0.00}{0.00} & \swodmetric{1.272}{0.024} & \swodmetric{0.018}{0.045} \\
 & 50 & \swodmetric{55.48}{0.70} & \swodmetric{2.287}{0.046} & \swodmetric{1.989}{0.019} & \swodmetric{63.38}{0.68} & \swodmetric{0.00}{0.00} & \swodmetric{1.220}{0.015} & \swodmetric{-0.139}{0.031} \\
 & 10 & \swodmetric{53.10}{0.71} & \swodmetric{2.387}{0.037} & \swodmetric{1.833}{0.011} & \swodmetric{69.26}{0.65} & \swodmetric{0.00}{0.00} & \swodmetric{1.322}{0.016} & \swodmetric{-0.212}{0.029} \\
\midrule[0.25pt]
\multirow{5}{*}{FlowMM} & 1000 & \swodmetric{17.20}{0.53} & \swodmetric{15.933}{0.240} & \swodmetric{3.418}{0.018} & \swodmetric{70.28}{0.65} & \swodmetric{0.00}{0.00} & \swodmetric{2.654}{0.082} & \swodmetric{1.326}{0.113} \\
 & 250 & \swodmetric{17.66}{0.54} & \swodmetric{15.437}{0.215} & \swodmetric{3.392}{0.020} & \swodmetric{69.04}{0.65} & \swodmetric{0.00}{0.00} & \swodmetric{2.591}{0.088} & \swodmetric{1.168}{0.130} \\
 & 100 & \swodmetric{17.24}{0.53} & \swodmetric{15.622}{0.235} & \swodmetric{3.411}{0.019} & \swodmetric{69.26}{0.65} & \swodmetric{0.00}{0.00} & \swodmetric{2.630}{0.077} & \swodmetric{1.242}{0.101} \\
 & 50 & \swodmetric{16.38}{0.52} & \swodmetric{15.732}{0.226} & \swodmetric{3.373}{0.019} & \swodmetric{68.52}{0.66} & \swodmetric{0.00}{0.00} & \swodmetric{2.927}{0.103} & \swodmetric{1.653}{0.136} \\
 & 10 & \swodmetric{7.26}{0.37} & \swodmetric{17.502}{0.230} & \swodmetric{3.325}{0.019} & \swodmetric{70.00}{0.63} & \swodmetric{0.00}{0.00} & \swodmetric{2.964}{0.135} & \swodmetric{1.442}{0.168} \\
\midrule[0.25pt]
\multirow{5}{*}{CrystalFlow} & 1000 & \swodmetric{40.96}{0.70} & \swodmetric{4.306}{0.089} & \swodmetric{2.206}{0.014} & \swodmetric{70.86}{0.59} & \swodmetric{0.02}{0.02} & \swodmetric{1.519}{0.028} & \swodmetric{0.477}{0.040} \\
 & 250 & \swodmetric{40.86}{0.70} & \swodmetric{4.288}{0.111} & \swodmetric{2.187}{0.013} & \swodmetric{70.28}{0.65} & \swodmetric{0.00}{0.00} & \swodmetric{1.478}{0.027} & \swodmetric{0.431}{0.043} \\
 & 100 & \swodmetric{40.98}{0.70} & \swodmetric{4.209}{0.101} & \swodmetric{2.168}{0.013} & \swodmetric{70.24}{0.65} & \swodmetric{0.00}{0.00} & \swodmetric{1.494}{0.025} & \swodmetric{0.373}{0.040} \\
 & 50 & \swodmetric{39.58}{0.69} & \swodmetric{3.919}{0.083} & \swodmetric{2.124}{0.011} & \swodmetric{69.78}{0.66} & \swodmetric{0.02}{0.02} & \swodmetric{1.564}{0.025} & \swodmetric{0.468}{0.040} \\
 & 10 & \swodmetric{29.76}{0.65} & \swodmetric{3.594}{0.074} & \swodmetric{2.036}{0.011} & \swodmetric{70.31}{0.65} & \swodmetric{0.00}{0.00} & \swodmetric{1.735}{0.023} & \swodmetric{0.586}{0.038} \\
\midrule[0.25pt]
\multirow{4}{*}{OMatG (ODE)} & 999 & \swodmetric{71.10}{0.30} & \swodmetric{0.577}{0.016} & \swodmetric{1.420}{0.020} & \swodmetric{85.00}{1.10} & \swodmetric{0.06}{0.04} & \swodmetric{0.694}{0.021} & \swodmetric{-0.876}{0.028} \\
 & 298 & \swodmetric{71.80}{0.90} & \swodmetric{0.579}{0.015} & \swodmetric{1.430}{0.020} & \swodmetric{86.10}{1.10} & \swodmetric{0.20}{0.07} & \swodmetric{0.715}{0.011} & \swodmetric{-0.861}{0.019} \\
 & 101 & \swodmetric{72.20}{0.80} & \swodmetric{1.246}{0.032} & \swodmetric{1.460}{0.020} & \swodmetric{85.00}{1.10} & \swodmetric{0.00}{0.00} & \swodmetric{1.070}{0.006} & \swodmetric{-0.501}{0.007} \\
 & 10 & \swodmetric{34.40}{2.10} & \swodmetric{12.160}{0.253} & \swodmetric{2.420}{0.020} & \swodmetric{32.20}{1.40} & \swodmetric{0.00}{0.00} & \swodmetric{2.677}{0.079} & \swodmetric{1.498}{0.081} \\
\midrule[0.25pt]
\multirow{4}{*}{OMatG (SDE)} & 1442 & \swodmetric{51.50}{2.10} & \swodmetric{1.140}{0.043} & \swodmetric{1.590}{0.020} & \swodmetric{78.40}{1.30} & \swodmetric{0.20}{0.10} & \swodmetric{0.960}{0.037} & \swodmetric{-0.316}{0.038} \\
 & 999 & \swodmetric{53.10}{1.40} & \swodmetric{1.191}{0.041} & \swodmetric{1.610}{0.020} & \swodmetric{77.50}{1.30} & \swodmetric{0.10}{0.07} & \swodmetric{1.005}{0.012} & \swodmetric{-0.308}{0.018} \\
 & 100 & \swodmetric{37.30}{0.60} & \swodmetric{16.140}{0.441} & \swodmetric{2.250}{0.020} & \swodmetric{65.80}{1.50} & \swodmetric{0.00}{0.00} & \swodmetric{2.153}{2.383} & \swodmetric{1.580}{1.998} \\
 & 10 & \swodmetric{36.70}{2.30} & \swodmetric{16.877}{0.360} & \swodmetric{2.360}{0.020} & \swodmetric{54.50}{1.50} & \swodmetric{0.00}{0.00} & \swodmetric{2.978}{0.159} & \swodmetric{1.428}{0.439} \\
\midrule[0.25pt]
\multirow{4}{*}{Crystalite} & 999 & \swodmetric{73.00}{1.60} & \swodmetric{1.046}{0.039} & \swodmetric{1.680}{0.020} & \swodmetric{78.10}{1.30} & \swodmetric{0.00}{0.00} & \swodmetric{0.971}{0.017} & \swodmetric{0.463}{0.017} \\
 & 299 & \swodmetric{72.40}{0.60} & \swodmetric{1.053}{0.047} & \swodmetric{1.740}{0.020} & \swodmetric{77.80}{1.30} & \swodmetric{0.08}{0.06} & \swodmetric{1.004}{0.018} & \swodmetric{0.450}{0.035} \\
 & 99 & \swodmetric{64.50}{1.20} & \swodmetric{1.823}{0.078} & \swodmetric{1.660}{0.020} & \swodmetric{78.60}{1.30} & \swodmetric{0.00}{0.00} & \swodmetric{1.130}{0.011} & \swodmetric{0.273}{0.026} \\
 & 9 & \swodmetric{22.90}{1.20} & \swodmetric{6.095}{0.211} & \swodmetric{3.180}{0.050} & \swodmetric{13.60}{1.10} & \swodmetric{0.00}{0.00} & \swodmetric{5.827}{0.219} & \swodmetric{4.249}{0.263} \\
\midrule[0.25pt]
\multirow{3}{*}{\textbf{OCFlow (ours)}} & 1000 & \swodmetric{80.60}{0.60} & \swodmetric{0.086}{0.003} & \swodmetric{0.460}{0.010} & \swodmetric{96.20}{0.80} & \swodmetric{6.90}{0.92} & \swodmetric{0.252}{0.004} & \swodmetric{-1.831}{0.004} \\
 & 100 & \swodmetric{80.90}{0.30} & \swodmetric{0.096}{0.003} & \swodmetric{0.490}{0.010} & \swodmetric{95.60}{0.70} & \swodmetric{5.62}{0.79} & \swodmetric{0.258}{0.003} & \swodmetric{-1.822}{0.017} \\
 & 10 & \swodmetric{78.80}{1.60} & \swodmetric{0.329}{0.004} & \swodmetric{0.970}{0.030} & \swodmetric{86.20}{0.10} & \swodmetric{0.20}{0.10} & \swodmetric{0.520}{0.005} & \swodmetric{-1.274}{0.006} \\
\bottomrule
\end{tabular}%
}
\end{table}

\subsection{Additional Observations on Optimal Coupling}
\label{sec:addi_eval}

\begin{table}[p]
\centering
\scriptsize
\newcommand{\ablmetric}[2]{\mbox{#1\hspace{0.5pt}\scalebox{0.6}{\normalfont(#2)}}}
\caption{\textbf{Coupling method comparison on MP-20 and MPTS-52 ID.} We compare CFM, Fractional OC, and OCFlow, with coupling details provided in Appendix~\ref{sec:coupling-comparison}. Metric definitions, units, and relaxation procedures follow Table~\ref{tab:indist}. Uncertainty estimates in parentheses are described in Appendix~\ref{sec:addi_sampling}. Bold and underline indicate the best and second-best values among the three methods at each NFE within each panel.}\label{tab:ablation-ot-id}
\setlength{\tabcolsep}{1.8pt}
\renewcommand{\arraystretch}{1.10}
\resizebox{\linewidth}{!}{%
\begin{tabular}{@{}llcccccccc@{}}
\toprule
Method & NFE & Valid $\uparrow$ & $|\Delta E|\downarrow$ & $\Delta S\downarrow$ & Conv. $\uparrow$ & S.U.N. $\uparrow$ & M.S.U.N. $\uparrow$ & $E_{\rm hull}\downarrow$ & $E_f\downarrow$ \\
\midrule
\multicolumn{10}{l}{\emph{MP-20 ID}} \\
\midrule
CFM & 10 & \ablmetric{85.50}{0.50} & \ablmetric{0.335}{0.018} & \ablmetric{0.610}{0.020} & \ablmetric{95.10}{0.70} & \ablmetric{\textbf{0.10}}{0.01} & \ablmetric{2.40}{0.64} & \ablmetric{0.572}{0.008} & \ablmetric{-0.752}{0.003} \\
Fractional OC & 10 & \ablmetric{\textbf{88.10}}{0.70} & \ablmetric{\underline{0.208}}{0.011} & \ablmetric{\underline{0.550}}{0.030} & \ablmetric{\underline{95.80}}{0.60} & \ablmetric{\underline{0.06}}{0.04} & \ablmetric{\underline{3.20}}{0.01} & \ablmetric{\underline{0.430}}{0.011} & \ablmetric{\underline{-0.903}}{0.026} \\
\textbf{OCFlow (ours)} & 10 & \ablmetric{\underline{87.20}}{0.60} & \ablmetric{\textbf{0.137}}{0.001} & \ablmetric{\textbf{0.460}}{0.010} & \ablmetric{\textbf{97.60}}{1.00} & \ablmetric{\textbf{0.10}}{0.00} & \ablmetric{\textbf{5.40}}{0.80} & \ablmetric{\textbf{0.363}}{0.008} & \ablmetric{\textbf{-0.976}}{0.057} \\
\cmidrule(lr){1-10}
CFM & 100 & \ablmetric{88.40}{0.10} & \ablmetric{0.039}{0.003} & \ablmetric{0.210}{0.020} & \ablmetric{97.30}{0.50} & \ablmetric{0.10}{0.04} & \ablmetric{9.70}{0.57} & \ablmetric{0.224}{0.013} & \ablmetric{-1.121}{0.037} \\
Fractional OC & 100 & \ablmetric{\underline{88.80}}{0.10} & \ablmetric{\underline{0.024}}{0.000} & \ablmetric{\underline{0.140}}{0.010} & \ablmetric{\underline{97.70}}{0.20} & \ablmetric{\underline{0.32}}{0.09} & \ablmetric{\underline{10.66}}{0.28} & \ablmetric{\underline{0.211}}{0.004} & \ablmetric{\textbf{-1.153}}{0.025} \\
\textbf{OCFlow (ours)} & 100 & \ablmetric{\textbf{88.90}}{0.10} & \ablmetric{\textbf{0.022}}{0.001} & \ablmetric{\textbf{0.130}}{0.000} & \ablmetric{\textbf{98.90}}{0.40} & \ablmetric{\textbf{0.38}}{0.07} & \ablmetric{\textbf{12.32}}{0.42} & \ablmetric{\textbf{0.203}}{0.005} & \ablmetric{\underline{-1.139}}{0.012} \\
\cmidrule(lr){1-10}
CFM & 1000 & \ablmetric{87.70}{0.30} & \ablmetric{0.026}{0.002} & \ablmetric{0.160}{0.020} & \ablmetric{96.60}{0.60} & \ablmetric{0.20}{0.03} & \ablmetric{9.00}{0.06} & \ablmetric{0.217}{0.009} & \ablmetric{-1.104}{0.040} \\
Fractional OC & 1000 & \ablmetric{\underline{89.40}}{0.40} & \ablmetric{\underline{0.018}}{0.002} & \ablmetric{\underline{0.090}}{0.010} & \ablmetric{\textbf{98.30}}{0.40} & \ablmetric{\underline{0.38}}{0.10} & \ablmetric{\underline{10.88}}{0.29} & \ablmetric{\underline{0.201}}{0.005} & \ablmetric{\underline{-1.145}}{0.015} \\
\textbf{OCFlow (ours)} & 1000 & \ablmetric{\textbf{90.10}}{1.30} & \ablmetric{\textbf{0.012}}{0.001} & \ablmetric{\textbf{0.070}}{0.010} & \ablmetric{\underline{98.20}}{0.20} & \ablmetric{\textbf{0.70}}{0.29} & \ablmetric{\textbf{14.30}}{1.18} & \ablmetric{\textbf{0.151}}{0.007} & \ablmetric{\textbf{-1.150}}{0.007} \\
\midrule
\multicolumn{10}{l}{\emph{MPTS-52 ID}} \\
\midrule
CFM & 10 & \ablmetric{76.40}{1.10} & \ablmetric{0.591}{0.029} & \ablmetric{0.940}{0.030} & \ablmetric{\textbf{90.20}}{1.30} & \ablmetric{\textbf{0.10}}{0.07} & \ablmetric{\underline{0.90}}{0.01} & \ablmetric{0.704}{0.013} & \ablmetric{-0.692}{0.024} \\
Fractional OC & 10 & \ablmetric{\underline{78.10}}{0.40} & \ablmetric{\underline{0.271}}{0.008} & \ablmetric{\underline{0.920}}{0.030} & \ablmetric{84.40}{1.60} & \ablmetric{\textbf{0.10}}{0.07} & \ablmetric{0.88}{0.06} & \ablmetric{\underline{0.536}}{0.002} & \ablmetric{\underline{-0.896}}{0.015} \\
\textbf{OCFlow (ours)} & 10 & \ablmetric{\textbf{79.40}}{0.50} & \ablmetric{\textbf{0.244}}{0.010} & \ablmetric{\textbf{0.910}}{0.030} & \ablmetric{\underline{84.60}}{1.60} & \ablmetric{\textbf{0.10}}{0.04} & \ablmetric{\textbf{1.40}}{0.14} & \ablmetric{\textbf{0.476}}{0.004} & \ablmetric{\textbf{-0.941}}{0.007} \\
\cmidrule(lr){1-10}
CFM & 100 & \ablmetric{\underline{82.40}}{1.10} & \ablmetric{0.101}{0.006} & \ablmetric{0.510}{0.030} & \ablmetric{\underline{92.20}}{1.20} & \ablmetric{\underline{0.10}}{0.07} & \ablmetric{3.00}{0.42} & \ablmetric{0.323}{0.000} & \ablmetric{-1.059}{0.033} \\
Fractional OC & 100 & \ablmetric{\textbf{82.60}}{0.40} & \ablmetric{\underline{0.083}}{0.006} & \ablmetric{\underline{0.480}}{0.030} & \ablmetric{92.00}{1.30} & \ablmetric{\textbf{0.20}}{0.14} & \ablmetric{\underline{4.50}}{0.64} & \ablmetric{\underline{0.296}}{0.013} & \ablmetric{\underline{-1.144}}{0.054} \\
\textbf{OCFlow (ours)} & 100 & \ablmetric{82.10}{0.10} & \ablmetric{\textbf{0.047}}{0.006} & \ablmetric{\textbf{0.360}}{0.040} & \ablmetric{\textbf{94.00}}{1.10} & \ablmetric{0.04}{0.03} & \ablmetric{\textbf{6.52}}{0.16} & \ablmetric{\textbf{0.235}}{0.006} & \ablmetric{\textbf{-1.206}}{0.021} \\
\cmidrule(lr){1-10}
CFM & 1000 & \ablmetric{\underline{81.60}}{0.60} & \ablmetric{0.103}{0.006} & \ablmetric{0.530}{0.030} & \ablmetric{\textbf{91.20}}{1.30} & \ablmetric{0.08}{0.06} & \ablmetric{4.04}{0.66} & \ablmetric{0.307}{0.016} & \ablmetric{-1.073}{0.004} \\
Fractional OC & 1000 & \ablmetric{\textbf{81.90}}{0.10} & \ablmetric{\underline{0.087}}{0.006} & \ablmetric{\underline{0.450}}{0.030} & \ablmetric{\underline{89.80}}{1.40} & \ablmetric{\underline{0.12}}{0.08} & \ablmetric{\underline{4.20}}{0.23} & \ablmetric{\underline{0.303}}{0.014} & \ablmetric{\underline{-1.125}}{0.003} \\
\textbf{OCFlow (ours)} & 1000 & \ablmetric{\textbf{81.90}}{1.20} & \ablmetric{\textbf{0.044}}{0.008} & \ablmetric{\textbf{0.290}}{0.040} & \ablmetric{89.50}{2.20} & \ablmetric{\textbf{0.20}}{0.07} & \ablmetric{\textbf{7.60}}{0.00} & \ablmetric{\textbf{0.215}}{0.007} & \ablmetric{\textbf{-1.204}}{0.036} \\
\bottomrule
\end{tabular}%
}
\end{table}

\begin{table}[p]
\centering
\tiny
\caption[]{\textbf{Coupling method comparison on MP-20 and MPTS-52 OOD} OOD results on MP-20 and MPTS-52, using the same metrics, units, and uncertainty conventions as the ID panels. Bold and underline mark the best and second-best values among the three methods at each NFE.}\label{tab:ablation-ot-ood}
\providecommand{\ablmetric}[2]{\mbox{#1\hspace{0.5pt}\scalebox{0.6}{\normalfont(#2)}}}
\setlength{\tabcolsep}{1.8pt}
\renewcommand{\arraystretch}{1.00}
\resizebox{\linewidth}{!}{%
\begin{tabular}{@{}llccccccc@{}}
\toprule
Method & NFE & Valid $\uparrow$ & $|\Delta E|\downarrow$ & $\Delta S\downarrow$ & Conv. $\uparrow$ & M.S.U.N. $\uparrow$ & $E_{\rm hull}\downarrow$ & $E_f\downarrow$ \\
\midrule
\multicolumn{9}{l}{\emph{MP-20 OOD}} \\
\midrule
CFM & 10 & \ablmetric{\textbf{80.00}}{0.70} & \ablmetric{0.739}{0.011} & \ablmetric{\underline{1.140}}{0.010} & \ablmetric{\textbf{87.90}}{1.00} & \ablmetric{\underline{0.00}}{0.00} & \ablmetric{0.850}{0.004} & \ablmetric{\underline{-1.182}}{0.001} \\
Fractional OC & 10 & \ablmetric{78.70}{0.60} & \ablmetric{\underline{0.560}}{0.011} & \ablmetric{1.170}{0.010} & \ablmetric{79.10}{1.30} & \ablmetric{\underline{0.00}}{0.00} & \ablmetric{\underline{0.680}}{0.006} & \ablmetric{-1.012}{0.000} \\
\textbf{OCFlow (ours)} & 10 & \ablmetric{\underline{78.80}}{1.60} & \ablmetric{\textbf{0.329}}{0.004} & \ablmetric{\textbf{0.970}}{0.030} & \ablmetric{\underline{86.20}}{0.10} & \ablmetric{\textbf{0.20}}{0.10} & \ablmetric{\textbf{0.520}}{0.005} & \ablmetric{\textbf{-1.274}}{0.006} \\
\cmidrule(lr){1-9}
CFM & 100 & \ablmetric{80.20}{0.30} & \ablmetric{0.103}{0.003} & \ablmetric{0.590}{0.010} & \ablmetric{92.10}{0.80} & \ablmetric{3.16}{0.68} & \ablmetric{0.269}{0.001} & \ablmetric{-1.700}{0.051} \\
Fractional OC & 100 & \ablmetric{\textbf{81.20}}{1.70} & \ablmetric{\textbf{0.091}}{0.002} & \ablmetric{\underline{0.530}}{0.010} & \ablmetric{\underline{93.50}}{0.80} & \ablmetric{\textbf{6.00}}{1.13} & \ablmetric{\textbf{0.248}}{0.002} & \ablmetric{\underline{-1.748}}{0.044} \\
\textbf{OCFlow (ours)} & 100 & \ablmetric{\underline{80.90}}{0.30} & \ablmetric{\underline{0.096}}{0.003} & \ablmetric{\textbf{0.490}}{0.010} & \ablmetric{\textbf{95.60}}{0.70} & \ablmetric{\underline{5.62}}{0.79} & \ablmetric{\underline{0.258}}{0.003} & \ablmetric{\textbf{-1.822}}{0.017} \\
\cmidrule(lr){1-9}
CFM & 1000 & \ablmetric{79.00}{1.00} & \ablmetric{0.107}{0.003} & \ablmetric{0.600}{0.010} & \ablmetric{92.90}{0.80} & \ablmetric{3.30}{0.42} & \ablmetric{0.262}{0.003} & \ablmetric{-1.708}{0.020} \\
Fractional OC & 1000 & \ablmetric{\textbf{81.60}}{0.50} & \ablmetric{\textbf{0.085}}{0.002} & \ablmetric{\underline{0.500}}{0.010} & \ablmetric{\underline{94.20}}{0.70} & \ablmetric{\underline{5.90}}{0.61} & \ablmetric{\textbf{0.244}}{0.001} & \ablmetric{\underline{-1.754}}{0.006} \\
\textbf{OCFlow (ours)} & 1000 & \ablmetric{\underline{80.60}}{0.60} & \ablmetric{\underline{0.086}}{0.003} & \ablmetric{\textbf{0.460}}{0.010} & \ablmetric{\textbf{96.20}}{0.80} & \ablmetric{\textbf{6.90}}{0.92} & \ablmetric{\underline{0.252}}{0.004} & \ablmetric{\textbf{-1.831}}{0.004} \\
\midrule
\multicolumn{9}{l}{\emph{MPTS-52 OOD}} \\
\midrule
CFM & 10 & \ablmetric{40.40}{0.30} & \ablmetric{1.907}{0.054} & \ablmetric{\underline{1.660}}{0.030} & \ablmetric{\textbf{22.40}}{1.80} & \ablmetric{\textbf{0.00}}{0.00} & \ablmetric{1.276}{0.039} & \ablmetric{-0.334}{0.051} \\
Fractional OC & 10 & \ablmetric{\underline{49.00}}{1.80} & \ablmetric{\underline{0.542}}{0.022} & \ablmetric{1.820}{0.050} & \ablmetric{13.00}{1.50} & \ablmetric{\textbf{0.00}}{0.00} & \ablmetric{\underline{0.680}}{0.005} & \ablmetric{\underline{-0.484}}{0.018} \\
\textbf{OCFlow (ours)} & 10 & \ablmetric{\textbf{54.90}}{1.70} & \ablmetric{\textbf{0.361}}{0.005} & \ablmetric{\textbf{1.500}}{0.020} & \ablmetric{\underline{20.80}}{1.80} & \ablmetric{\textbf{0.00}}{0.00} & \ablmetric{\textbf{0.553}}{0.012} & \ablmetric{\textbf{-0.906}}{0.044} \\
\cmidrule(lr){1-9}
CFM & 100 & \ablmetric{\textbf{65.30}}{0.60} & \ablmetric{0.161}{0.005} & \ablmetric{1.090}{0.020} & \ablmetric{56.80}{2.20} & \ablmetric{0.20}{0.00} & \ablmetric{0.396}{0.013} & \ablmetric{-1.194}{0.049} \\
Fractional OC & 100 & \ablmetric{\underline{63.20}}{1.10} & \ablmetric{\underline{0.118}}{0.004} & \ablmetric{\underline{0.920}}{0.020} & \ablmetric{\underline{57.40}}{2.20} & \ablmetric{\underline{0.84}}{0.24} & \ablmetric{\underline{0.321}}{0.002} & \ablmetric{\underline{-1.263}}{0.009} \\
\textbf{OCFlow (ours)} & 100 & \ablmetric{60.00}{1.50} & \ablmetric{\textbf{0.089}}{0.003} & \ablmetric{\textbf{0.900}}{0.020} & \ablmetric{\textbf{59.00}}{2.20} & \ablmetric{\textbf{2.12}}{0.65} & \ablmetric{\textbf{0.269}}{0.005} & \ablmetric{\textbf{-1.349}}{0.018} \\
\cmidrule(lr){1-9}
CFM & 1000 & \ablmetric{\underline{62.20}}{0.80} & \ablmetric{0.145}{0.005} & \ablmetric{1.010}{0.030} & \ablmetric{\underline{58.00}}{2.20} & \ablmetric{0.60}{0.06} & \ablmetric{0.367}{0.001} & \ablmetric{-1.197}{0.003} \\
Fractional OC & 1000 & \ablmetric{\textbf{67.90}}{3.50} & \ablmetric{\underline{0.117}}{0.004} & \ablmetric{\underline{0.920}}{0.020} & \ablmetric{55.80}{2.30} & \ablmetric{\underline{0.90}}{0.04} & \ablmetric{\underline{0.317}}{0.001} & \ablmetric{\underline{-1.249}}{0.013} \\
\textbf{OCFlow (ours)} & 1000 & \ablmetric{59.40}{1.50} & \ablmetric{\textbf{0.078}}{0.003} & \ablmetric{\textbf{0.820}}{0.030} & \ablmetric{\textbf{66.00}}{3.40} & \ablmetric{\textbf{3.30}}{0.21} & \ablmetric{\textbf{0.258}}{0.003} & \ablmetric{\textbf{-1.348}}{0.019} \\
\bottomrule
\end{tabular}%
}
\end{table}

\begin{table}[t]
\centering
\small
\setlength{\tabcolsep}{4pt}
\renewcommand{\arraystretch}{1.1}
\caption{\textbf{CFM sampling settings in Tables~\ref{tab:ablation-ot-id} and~\ref{tab:ablation-ot-ood}.}
$c_{\mathbf{X}},r_{\mathbf{X}}$ and $c_{\mathbf{L}},r_{\mathbf{L}}$ are the coordinate and lattice velocity scales and slopes, $T$ is the species sampling temperature, and $K_S$ is the number of species steps.
Fractional OC and OCFlow use these values except for the settings in Table~\ref{tab:sampler-oc}.}
\label{tab:sampler-cfm}
\begin{tabular}{@{}llrrrrrrr@{}}
\toprule
Dataset & Regime & NFE & $c_{\mathbf{X}}$ & $r_{\mathbf{X}}$ & $c_{\mathbf{L}}$ & $r_{\mathbf{L}}$ & $T$ & $K_S$ \\
\midrule
\multirow{6}{*}{MP-20} & ID & 10 & 1 & 9 & 1.5 & 0 & 1.6 & 6 \\
 & ID & 100 & 3 & 14 & 2.5 & 0.5 & 1.8 & 80 \\
 & ID & 1,000 & 3 & 14 & 2.5 & 0.5 & 1.8 & 800 \\
 & OOD & 10 & 0.825 & 8 & 2.5 & 0.5 & 1.2 & 7 \\
 & OOD & 100 & 3 & 14 & 2.5 & 0.5 & 1.2 & 70 \\
 & OOD & 1,000 & 3 & 14 & 2.5 & 0.5 & 1.2 & 700 \\
\midrule
\multirow{6}{*}{MPTS-52} & ID & 10 & 1 & 9 & 1.5 & 0 & 1.6 & 6 \\
 & ID & 100 & 3 & 14 & 2.5 & 0.5 & 1.4 & 80 \\
 & ID & 1,000 & 3 & 14 & 2.5 & 0.5 & 1.4 & 800 \\
 & OOD & 10 & 1.1 & 8 & 2.5 & 0.5 & 1.2 & 7 \\
 & OOD & 100 & 3 & 14 & 2.5 & 0.5 & 1.5 & 70 \\
 & OOD & 1,000 & 3 & 14 & 2.5 & 0.5 & 1.5 & 700 \\
\bottomrule
\end{tabular}
\end{table}

\begin{table}[t]
\centering
\small
\setlength{\tabcolsep}{4pt}
\renewcommand{\arraystretch}{1.1}
\caption{\textbf{Sampling settings shared by Fractional OC and OCFlow in Tables~\ref{tab:ablation-ot-id} and~\ref{tab:ablation-ot-ood}.}
These six settings replace the corresponding CFM values in Table~\ref{tab:sampler-cfm}, with all remaining settings unchanged.}
\label{tab:sampler-oc}
\begin{tabular}{@{}llrrrrrrr@{}}
\toprule
Dataset & Regime & NFE & $c_{\mathbf{X}}$ & $r_{\mathbf{X}}$ & $c_{\mathbf{L}}$ & $r_{\mathbf{L}}$ & $T$ & $K_S$ \\
\midrule
\multirow{4}{*}{MP-20} & ID & 10 & 0.75 & 12 & 1.5 & 0 & 1.6 & 8 \\
 & OOD & 10 & 0.825 & 11 & 1.5 & 0.5 & 1.2 & 7 \\
 & ID & 1,000 & 3 & 17 & 2.5 & 0 & 1.5 & 750 \\
 & OOD & 1,000 & 3.75 & 12 & 2.5 & 0 & 1.2 & 700 \\
\midrule
\multirow{2}{*}{MPTS-52} & ID & 1,000 & 3 & 17 & 2.5 & 0 & 1.5 & 750 \\
 & OOD & 1,000 & 3 & 17 & 1.5 & 0 & 1.5 & 700 \\
\bottomrule
\end{tabular}
\end{table}

The coupling ablation in Tables~\ref{tab:ablation-ot-id} and ~\ref{tab:ablation-ot-ood} show that translation-aligned Cartesian OC improves relaxation quality and M.S.U.N.\ yield over Fractional OC in most settings, achieving the smallest $\Delta S$ in all 12 settings. OCFlow also achieves the lowest $E_{\rm hull}$ in 10 of the 12 settings. The only exceptions are MP-20 OOD at 100 and 1,000 NFEs, where Fractional OC yields lower values.
For the path-length comparison in Table~\ref{tab:coupling-comparison}, we draw two uniform coordinate priors for each training structure and reuse them across all coupling methods. For each pair, we compute the RMSD of the centered coordinate displacements in the Cartesian metric of the data cell, then average over structures and prior draws. OCFlow reduces the mean path length by 21.2\% on MP-20 and 19.3\% on MPTS-52 relative to Fractional OC.

These measurements describe conditional coordinate paths, while the straightness of the learned marginal flow depends on its velocity along generated trajectories~\citep[Section~3]{pooladian2023multisample}\citep[Section~3.2]{tong2024improving}. Establishing a reduction in trajectory curvature or numerical integration error therefore requires separate measurements.

\begin{figure}[t]
\centering
\includegraphics[width=\linewidth,height=0.35\textheight,keepaspectratio]{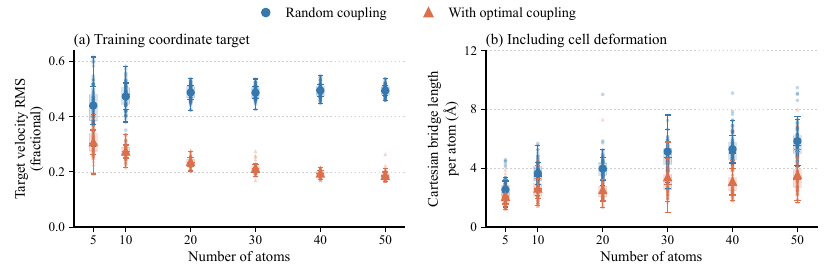}
\caption{
\textbf{Effect of OC across system sizes.}
For each atom count, we compare random index-wise coupling with OC over 100 sampled structures.
(a) RMS magnitude of the training coordinate target in fractional coordinates.
(b) Cartesian bridge length per atom after accounting for cell deformation.
OC produces shorter transport targets under both measures, with the gap generally increasing for larger systems.
Error bars indicate the variation across sampled structures.
}
\label{fig:coupling-vs-natoms}
\end{figure}

Figure~\ref{fig:coupling-vs-natoms} compares random index-wise coupling with OCFlow for 100 structures at each atom count $N\in\{5,10,20,30,40,50\}$.
Panel~(a) measures the target velocity RMS in fractional coordinates, while panel~(b) includes cell deformation in the Cartesian bridge length per atom.
OC shortens the targets under both measures, with a generally larger separation at larger atom counts.
This trend supports resolving site correspondence when constructing paths for larger systems and is consistent with the OOD improvements in Tables~\ref{tab:ablation-ot-id} and ~\ref{tab:ablation-ot-ood}.

\subsection{Comparison with Existing Couplings}
\label{sec:coupling-comparison}

Table~\ref{tab:coupling-comparison} compares translation handling, rotational alignment, periodic-image selection, and assignment cost.
The first two determine how equivalent representations are aligned, while the latter two determine how site displacements are measured in the periodic cell.

\begin{figure}[t]
\centering
\includegraphics[width=\linewidth]{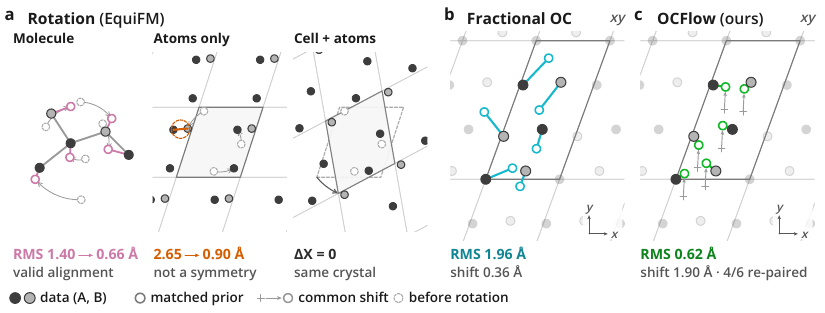}
\caption{\textbf{Rotational and translational alignment in toy examples.}
(a) Two-dimensional examples. For a molecule, centering, Hungarian assignment, and the Kabsch rotation of Equivariant Flow Matching~\citep{klein2023equivariant} shorten the RMSD from 1.40 to 0.66~\AA{}, a valid alignment because a global rotation is a symmetry of the molecule and the isotropic prior.
In a crystal, rotating the atomic positions relative to a fixed lattice generally changes the periodic structure (here a B-A contact across the cell boundary shortens from 2.65 to 0.90~\AA{}), whereas rotating the lattice and atoms together leaves the fractional coordinates $\mathbf{X}$ unchanged.
(b, c) A three-dimensional toy crystal ($a=4$~\AA{}, $b=8$~\AA{}, $\gamma=70^\circ$, $c=5$~\AA{} normal to the $ab$ plane) in $xy$ projection, with a prior made by translating the data by $\boldsymbol{\tau}_0$ ($|\boldsymbol{\tau}_0|=2.08$~\AA{}), adding isotropic Gaussian noise ($\sigma=0.35$~\AA{}), and reordering the atoms.
Open circles mark matched prior sites after the common shift, and lines join them to their data atoms.
Fractional OC assigns sites at the sampled origin and keeps this assignment after mean removal (0.36~\AA{}), recovering 2 of the 6 planted pairs.
OCFlow searches the translation before assignment ($|\boldsymbol{\tau}|=1.90$~\AA{}, gray arrows), re-pairs 4 of the 6 sites relative to Fractional OC, and recovers all six.
RMSD is computed as for the path lengths in Table~\ref{tab:coupling-comparison}.}
\label{fig:coupling-toy}
\end{figure}

\textbf{Translation.}
CFM pairs sites by index and subtracts the mean displacement~\citep{miller2024flowmm}.
Fractional coordinate OC also subtracts the mean displacement, but after choosing the assignment at the sampled prior origin.
Equivariant Flow Matching~\citep{klein2023equivariant} uses mean-free coordinates, which remove a common translation for the unweighted squared Euclidean cost.
Under periodic boundaries, mean-centering is optimal for a given assignment and selected images, but translating the prior can change both.
OCFlow therefore searches over translations before assignment, using a $4\times4\times4$ grid followed by mean-displacement refinement (Section~\ref{sec:prior-matching}).
Hungarian matching solves the assignment for the resulting translation.
The subsequent translation refinement and centering retain that assignment (Section~\ref{sec:local_otcfm}).
In Figure~\ref{fig:coupling-toy}b,c, Fractional OC fixes the assignment at the sampled prior origin, whereas OCFlow's search before assignment recovers the planted pairs.

\textbf{Rotation.}
Equivariant Flow Matching approximates within-pair alignment by Hungarian permutation followed by Kabsch rotation~\citep{klein2023equivariant}.
With correspondences fixed, the rotation subproblem is the orientation-preserving orthogonal Procrustes problem, solved by the SVD-based Kabsch-Umeyama construction~\citep{lawrence2019kabsch}.
Both molecules and periodic crystals are physically equivalent under a rigid global rotation.
In our representation, jointly rotating the lattice and atomic positions leaves the fractional coordinates $\mathbf{X}$ and the six cell parameters unchanged, making a separate rotational alignment unnecessary~\citep[Section~2.1]{miller2024flowmm}.
The CFM and fractional OC constructions considered here use the same representation.
Figure~\ref{fig:coupling-toy}a contrasts the joint rotation of the lattice and atoms with rotating the atomic positions relative to a fixed lattice.
For orthogonal symmetry actions, an invariant prior and an equivariant continuous flow induce an invariant output density~\citep[Sections~3-4]{kohler2020equivariant}.
This is a property of the model and distribution, distinct from the frame invariance of its coordinate representation.
The matching uses the given data-cell basis without searching over equivalent basis descriptions.

\textbf{Periodic image.}
Each site pair admits images separated by integer lattice vectors.
CFM and Fractional OC wrap each fractional component into $[-1/2,1/2]$.
For a nonorthogonal cell, the resulting image may differ from the closest image in Cartesian distance.
OCFlow compares the wrapped image with its 26 neighbors and selects the shortest candidate in the data-cell Cartesian metric (Equation~\eqref{eq:image-selection}).
The selected displacement determines the assignment cost and the coordinate target.
The nonperiodic particle systems considered in Equivariant Flow Matching require no image selection.

\textbf{Distance.}
Fractional coordinate OC weights fractional axes equally, regardless of the cell lengths and angles.
Equivariant Flow Matching uses Euclidean distances between Cartesian particle coordinates.
OCFlow uses the squared Cartesian cost in the data cell, $C_{ij}(\boldsymbol{\tau})=\|\Delta_{ij}(\boldsymbol{\tau})\mathbf{L_M}_0\|_2^2$ (Equation~\eqref{eq:cartesian-matching-cost}).
The translation search also uses the data-cell Cartesian metric, with the preliminary wrapped-image score described in Section~\ref{sec:prior-matching}.
The coordinate path and velocity target remain in fractional coordinates.

\subsection{Stability after relaxation}
\label{sec:relaxed-stability}
We repeat the three-MLIP hull evaluation after relaxing subsets of 1,000 generated MP-20 structures per setting with MACE-MPA-0 for at most 500 steps.
OCFlow retains the lowest mean formation energy at each nominal NFE budget.
For ID generation, it achieves the highest mean strict S.U.N.\ rate within the 100-NFE group, while Crystalite yields more M.S.U.N.\ structures at that budget and MiAD achieves higher strict S.U.N.\ rates at larger budgets.

The OOD advantage persists after relaxation.
OCFlow yields 18.00\% and 22.00\% M.S.U.N.\ at 100 and 1,000 NFEs, respectively, 1.7 and 2.0 times the strongest baseline at the corresponding budgets.
At 10 NFEs, its yield exceeds the strongest baseline by more than twentyfold.
These results show that the OOD gain remains after both OCFlow and baseline structures undergo the same relaxation procedure.

\subsection{Computational Cost}
\label{sec:runtime}
\textbf{Training overhead.}
Table~\ref{tab:training-runtime} measures the cost of constructing coordinate targets with OC while holding the rest of the training loop unchanged.
Each dataset uses two paired measurements on one NVIDIA B200 with batch size 64.
Each worker runs training with and without OC in opposite orders, with 100 warm-up and 1,000 measured steps per mode.
Projected epoch times give mean overheads of 7.42\% on MP-20 and 4.04\% on MPTS-52.
The assignment block, including cost matrices and Hungarian solves, takes 20.8~ms per batch on MP-20 and 19.5~ms on MPTS-52.

\textbf{Sampling time.}
Table~\ref{tab:runtime} reports seconds per generated structure using the same hardware and sequence of MP-20 atom counts.
OCFlow is timed at 100 NFEs, with species unmasking spread over all 100 steps.
These timings reflect architectural and implementation costs as well as the NFE budget.

\begin{table}[htbp]
\small
\centering
\providecommand{\claudecaption}[2]{\caption{#1}\label{#2}}
\caption{\textbf{Training overhead of coordinate coupling.} Epoch times are projected from training-step measurements on one NVIDIA B200 with batch size 64, using 100 warm-up and 1,000 measured steps per mode. Times are averaged over two paired runs with reversed execution order, and the reported increase is the mean paired overhead.}
\label{tab:training-runtime}
\setlength{\tabcolsep}{8pt}
\renewcommand{\arraystretch}{1.10}
\begin{tabular}{@{}l c c c@{}}
\toprule
Dataset & Without OC (s/epoch) & With OC (s/epoch) & Increase (\%) \\
\midrule
MP-20 & 122.700 & 131.800 & 7.420 \\
MPTS-52 & 150.080 & 156.100 & 4.040 \\
\bottomrule
\end{tabular}
\end{table}

\begin{table}[htbp]
\small
\centering
\providecommand{\claudecaption}[2]{\caption{#1}\label{#2}}
\providecommand{\apxmetric}[2]{\mbox{#1\,{\tiny\normalfont(#2)}}}
\caption{\textbf{Sampling time on MP-20.} Seconds per structure on one NVIDIA B200 with batch size 64, using the same sequence of 832 atom counts for each model. The first 64 structures provide warm-up, and the remaining 768 are timed. Parentheses give the standard deviation over five repeats. Timers cover sampling and, for ADiT, VAE decoding, excluding checkpoint loading, evaluation, relaxation, and file output. NFEs count network evaluations.}
\label{tab:runtime}
\setlength{\tabcolsep}{8pt}
\renewcommand{\arraystretch}{1.10}
\begin{tabular}{@{}l l c@{}}
\toprule
Model & NFE & Seconds/structure ($\downarrow$) \\
\midrule
\multirow{3}{*}{MatterGen} & 100 & \apxmetric{0.114}{0.001} \\
 & 200 & \apxmetric{0.228}{0.002} \\
 & 2000 & \apxmetric{2.278}{0.016} \\
\midrule
CrystalFlow & 100 & \apxmetric{0.021}{0.001} \\
\midrule
FlowMM & 250 & \apxmetric{0.130}{0.008} \\
\midrule
ADiT & 250 & \apxmetric{0.050}{0.000} \\
\midrule
\textbf{OCFlow (ours)} & 100 & \apxmetric{0.103}{0.002} \\
\bottomrule
\end{tabular}
\end{table}

\subsection{Examples of Generated and Relaxed Structures}
\label{sec:structure-gallery}
\begin{figure}[p]
\centering
\includegraphics[width=\textwidth,height=0.80\textheight,keepaspectratio]{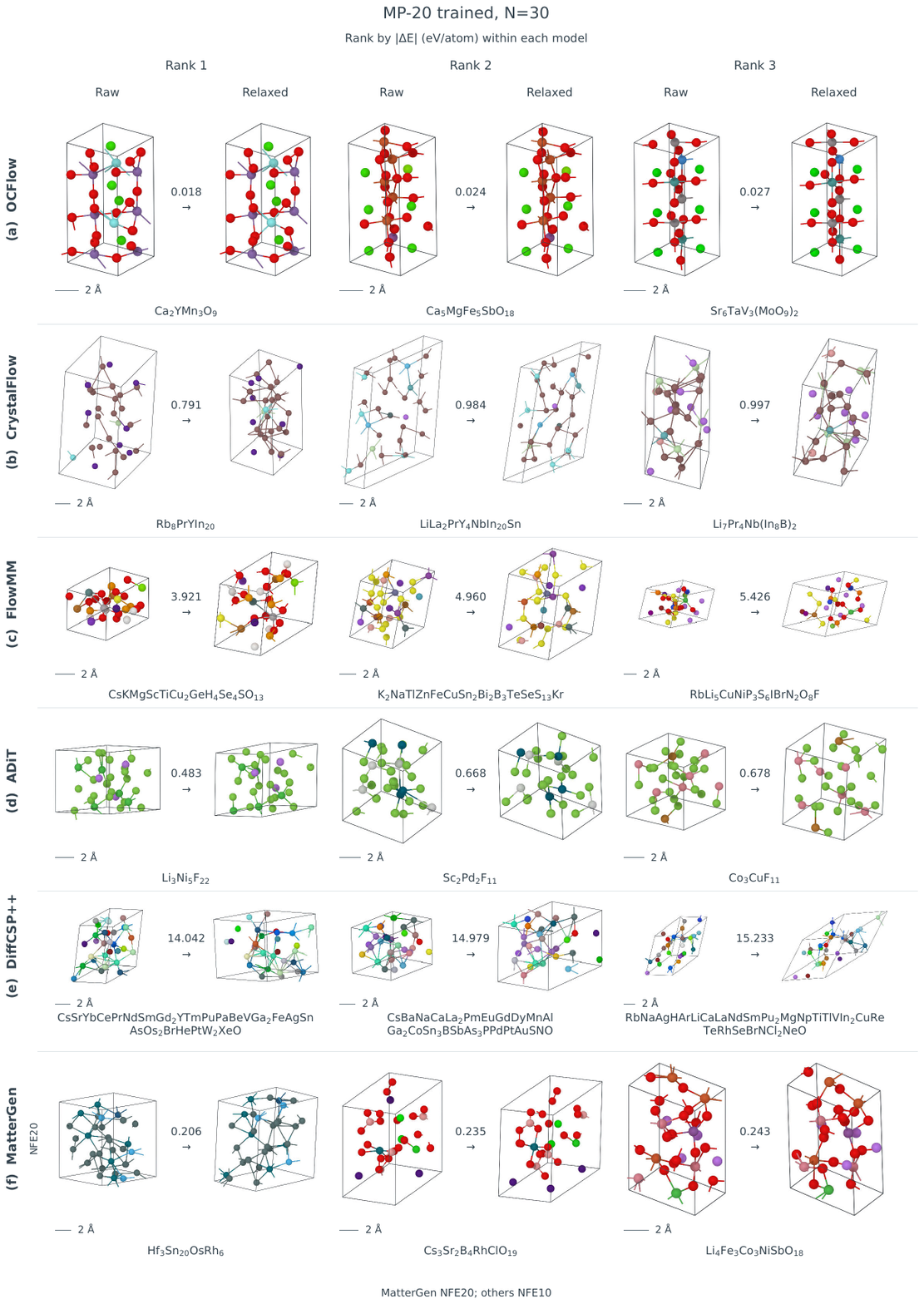}
\caption{\textbf{Generated and relaxed structures from MP-20-trained models at $N=30$ (ranks 1-3).} Rows show (a) OCFlow, (b) CrystalFlow, (c) FlowMM, (d) ADiT, (e) DiffCSP++, and (f) MatterGen. Samples are ranked within each model by increasing absolute per-atom energy change upon relaxation, $|\Delta E|$ (eV/atom), with raw and relaxed structures shown side by side. MatterGen uses 20 NFEs; the other models use 10 NFEs. Scale bars indicate 2~\AA.}
\label{fig:mp20-sixmodel-n30-ranks-1-3}
\end{figure}

\begin{figure}[p]
\centering
\includegraphics[width=\textwidth,height=0.80\textheight,keepaspectratio]{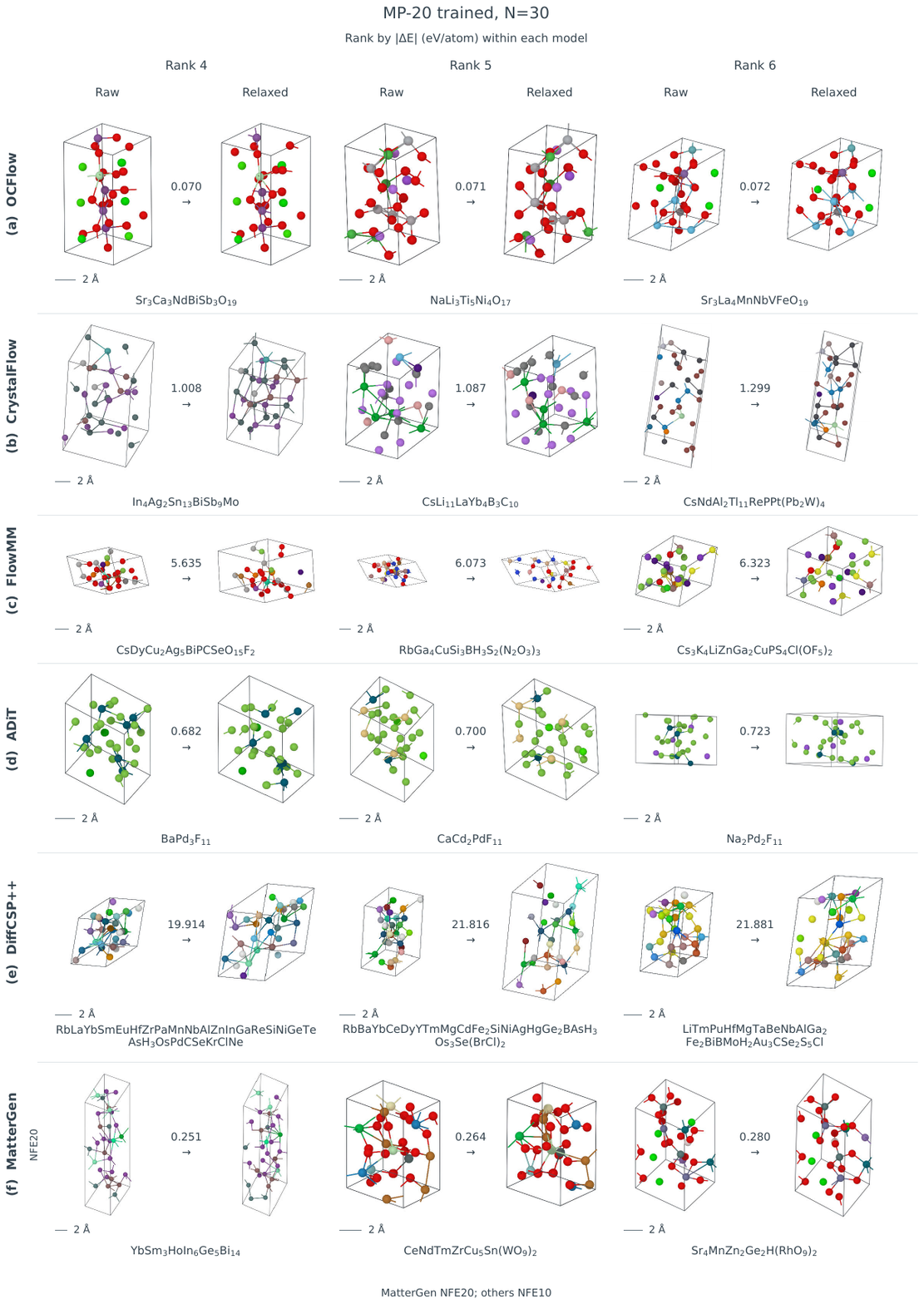}
\caption{\textbf{Generated and relaxed structures from MP-20-trained models at $N=30$ (ranks 4-6).} Rows show (a) OCFlow, (b) CrystalFlow, (c) FlowMM, (d) ADiT, (e) DiffCSP++, and (f) MatterGen. Samples are ranked within each model by increasing absolute per-atom energy change upon relaxation, $|\Delta E|$ (eV/atom), with raw and relaxed structures shown side by side. MatterGen uses 20 NFEs; the other models use 10 NFEs. Scale bars indicate 2~\AA.}
\label{fig:mp20-sixmodel-n30-ranks-4-6}
\end{figure}

\begin{figure}[p]
\centering
\includegraphics[width=\textwidth,height=0.80\textheight,keepaspectratio]{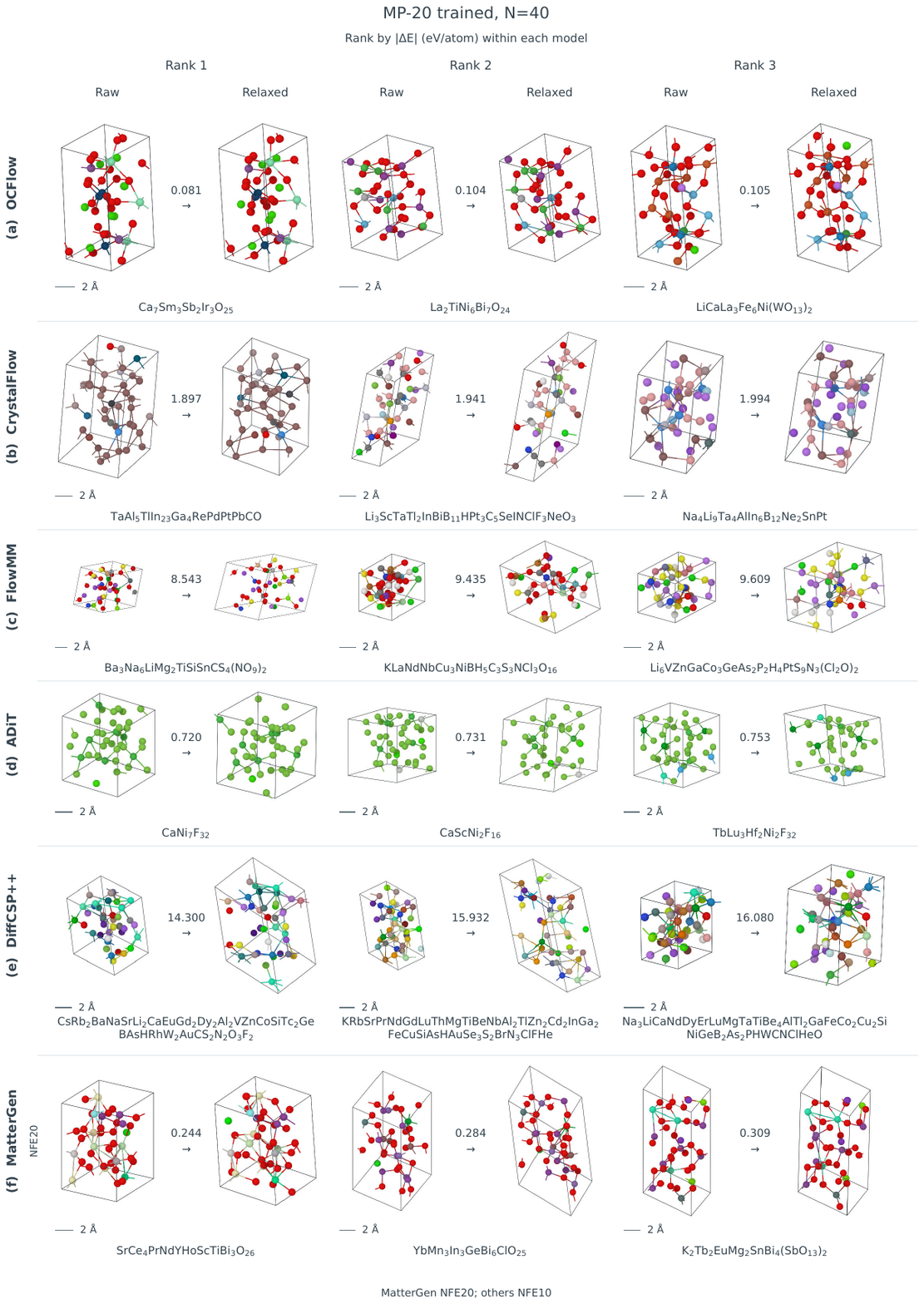}
\caption{\textbf{Generated and relaxed structures from MP-20-trained models at $N=40$ (ranks 1-3).} Rows show (a) OCFlow, (b) CrystalFlow, (c) FlowMM, (d) ADiT, (e) DiffCSP++, and (f) MatterGen. Samples are ranked within each model by increasing absolute per-atom energy change upon relaxation, $|\Delta E|$ (eV/atom), with raw and relaxed structures shown side by side. MatterGen uses 20 NFEs; the other models use 10 NFEs. Scale bars indicate 2~\AA.}
\label{fig:mp20-sixmodel-n40-ranks-1-3}
\end{figure}

\begin{figure}[p]
\centering
\includegraphics[width=\textwidth,height=0.80\textheight,keepaspectratio]{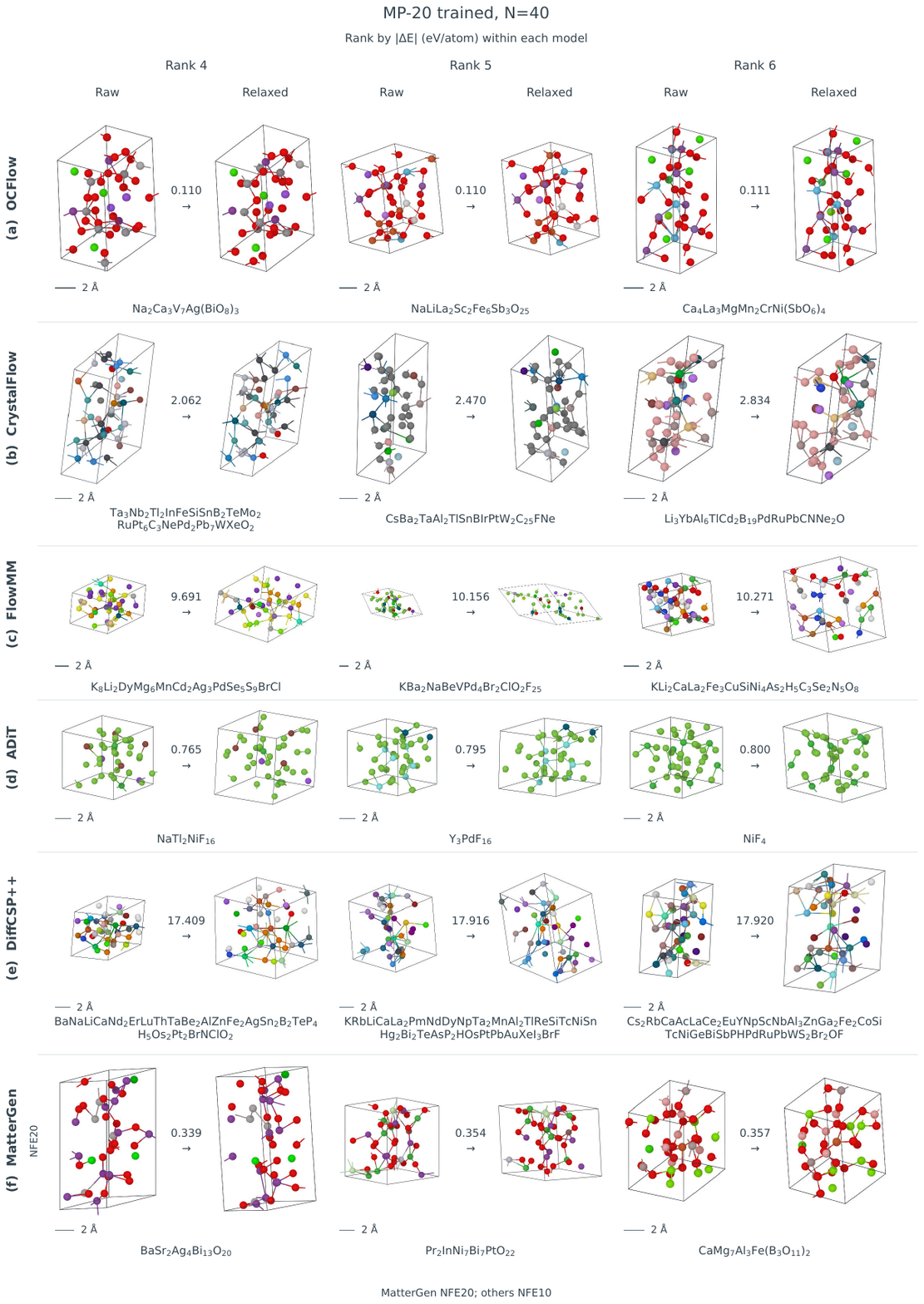}
\caption{\textbf{Generated and relaxed structures from MP-20-trained models at $N=40$ (ranks 4-6).} Rows show (a) OCFlow, (b) CrystalFlow, (c) FlowMM, (d) ADiT, (e) DiffCSP++, and (f) MatterGen. Samples are ranked within each model by increasing absolute per-atom energy change upon relaxation, $|\Delta E|$ (eV/atom), with raw and relaxed structures shown side by side. MatterGen uses 20 NFEs; the other models use 10 NFEs. Scale bars indicate 2~\AA.}
\label{fig:mp20-sixmodel-n40-ranks-4-6}
\end{figure}

\begin{figure}[p]
\centering
\includegraphics[width=\textwidth,height=0.80\textheight,keepaspectratio]{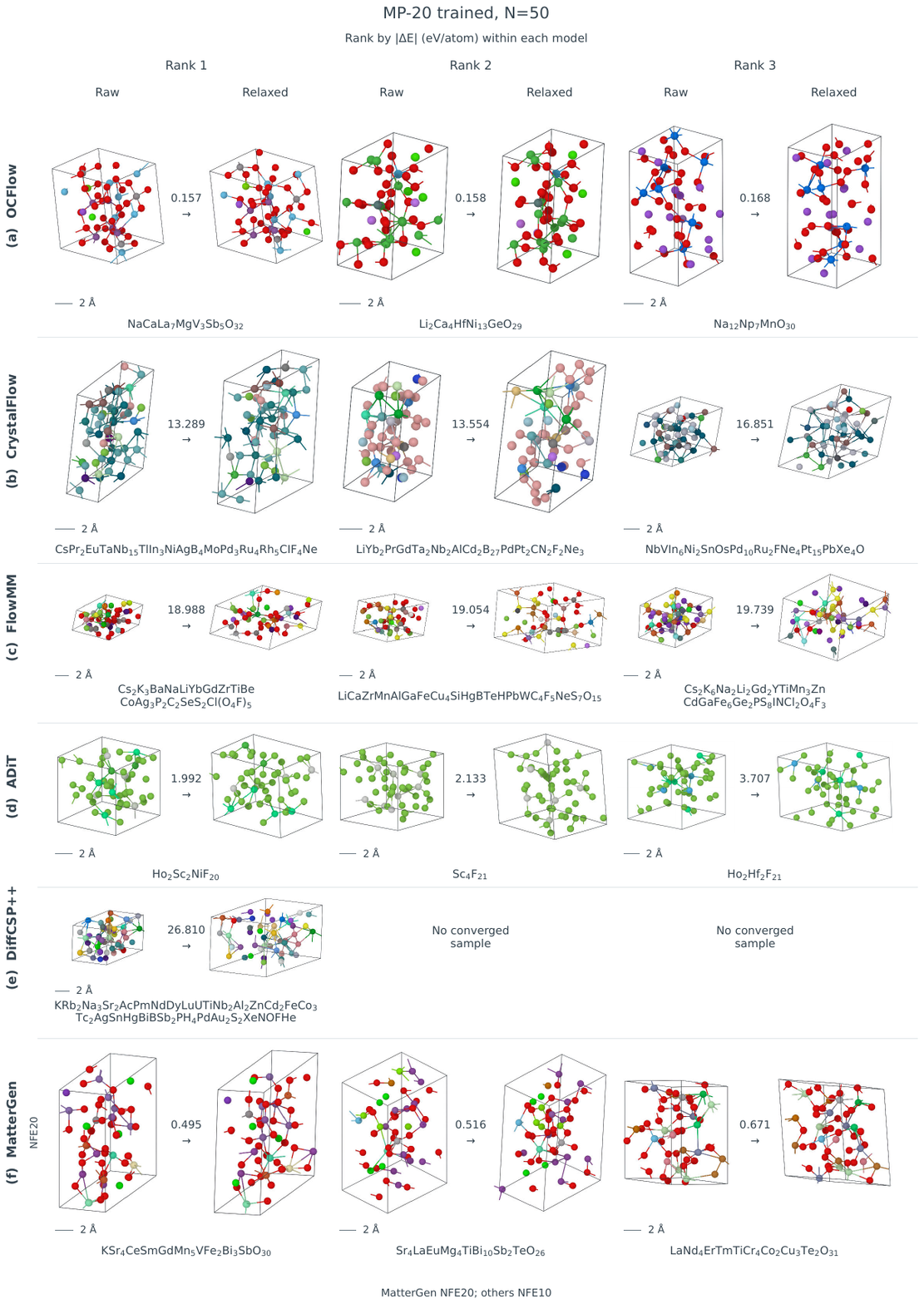}
\caption{\textbf{Generated and relaxed structures from MP-20-trained models at $N=50$ (ranks 1-3).} Rows show (a) OCFlow, (b) CrystalFlow, (c) FlowMM, (d) ADiT, (e) DiffCSP++, and (f) MatterGen. Samples are ranked within each model by increasing absolute per-atom energy change upon relaxation, $|\Delta E|$ (eV/atom), with raw and relaxed structures shown side by side. MatterGen uses 20 NFEs; the other models use 10 NFEs. Scale bars indicate 2~\AA.}
\label{fig:mp20-sixmodel-n50-ranks-1-3}
\end{figure}

\begin{figure}[p]
\centering
\includegraphics[width=\textwidth,height=0.80\textheight,keepaspectratio]{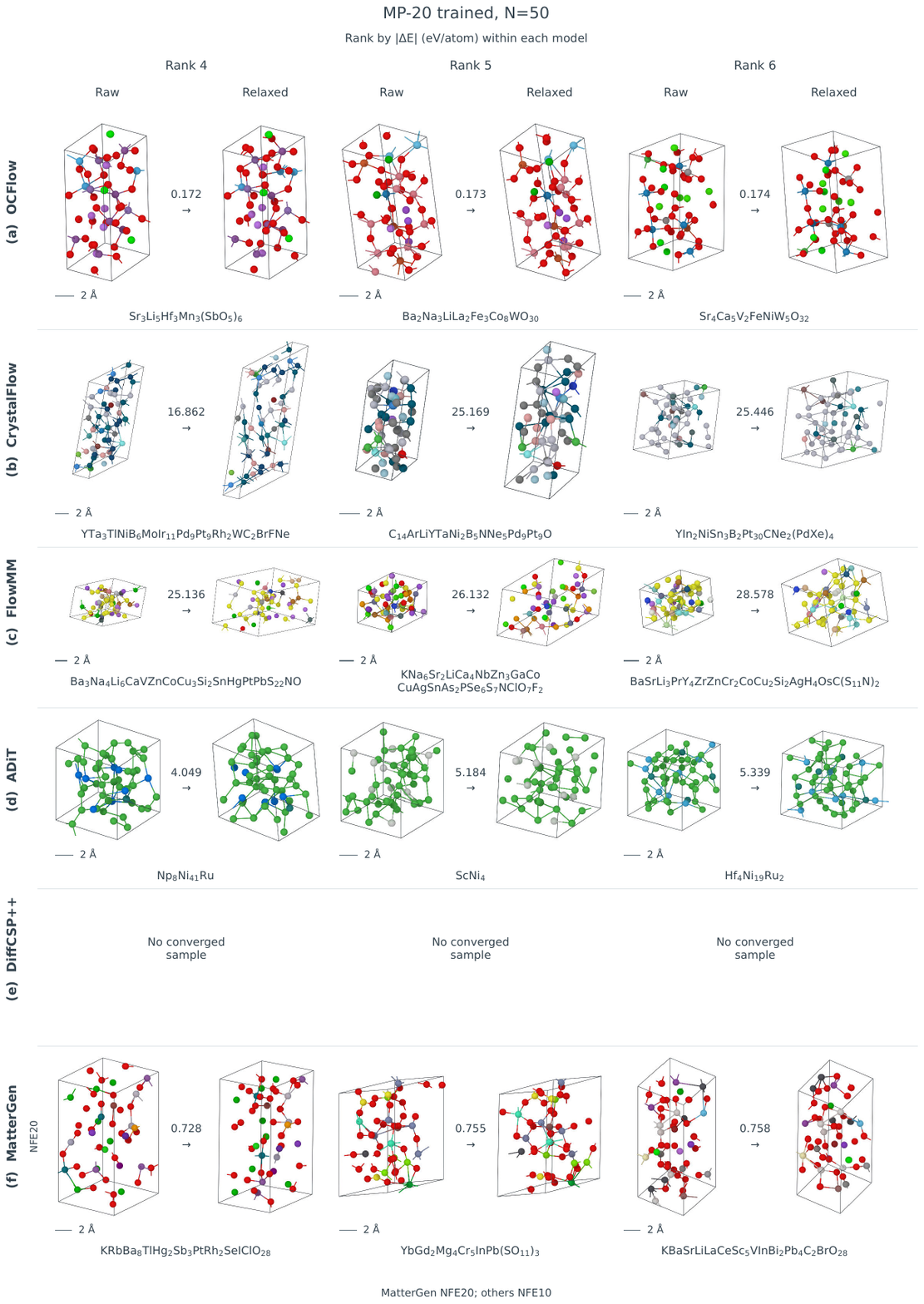}
\caption{\textbf{Generated and relaxed structures from MP-20-trained models at $N=50$ (ranks 4-6).} Rows show (a) OCFlow, (b) CrystalFlow, (c) FlowMM, (d) ADiT, (e) DiffCSP++, and (f) MatterGen. Samples are ranked within each model by increasing absolute per-atom energy change upon relaxation, $|\Delta E|$ (eV/atom), with raw and relaxed structures shown side by side. MatterGen uses 20 NFEs; the other models use 10 NFEs. Scale bars indicate 2~\AA.}
\label{fig:mp20-sixmodel-n50-ranks-4-6}
\end{figure}

\begin{figure}[p]
\centering
\includegraphics[width=\textwidth,height=0.80\textheight,keepaspectratio]{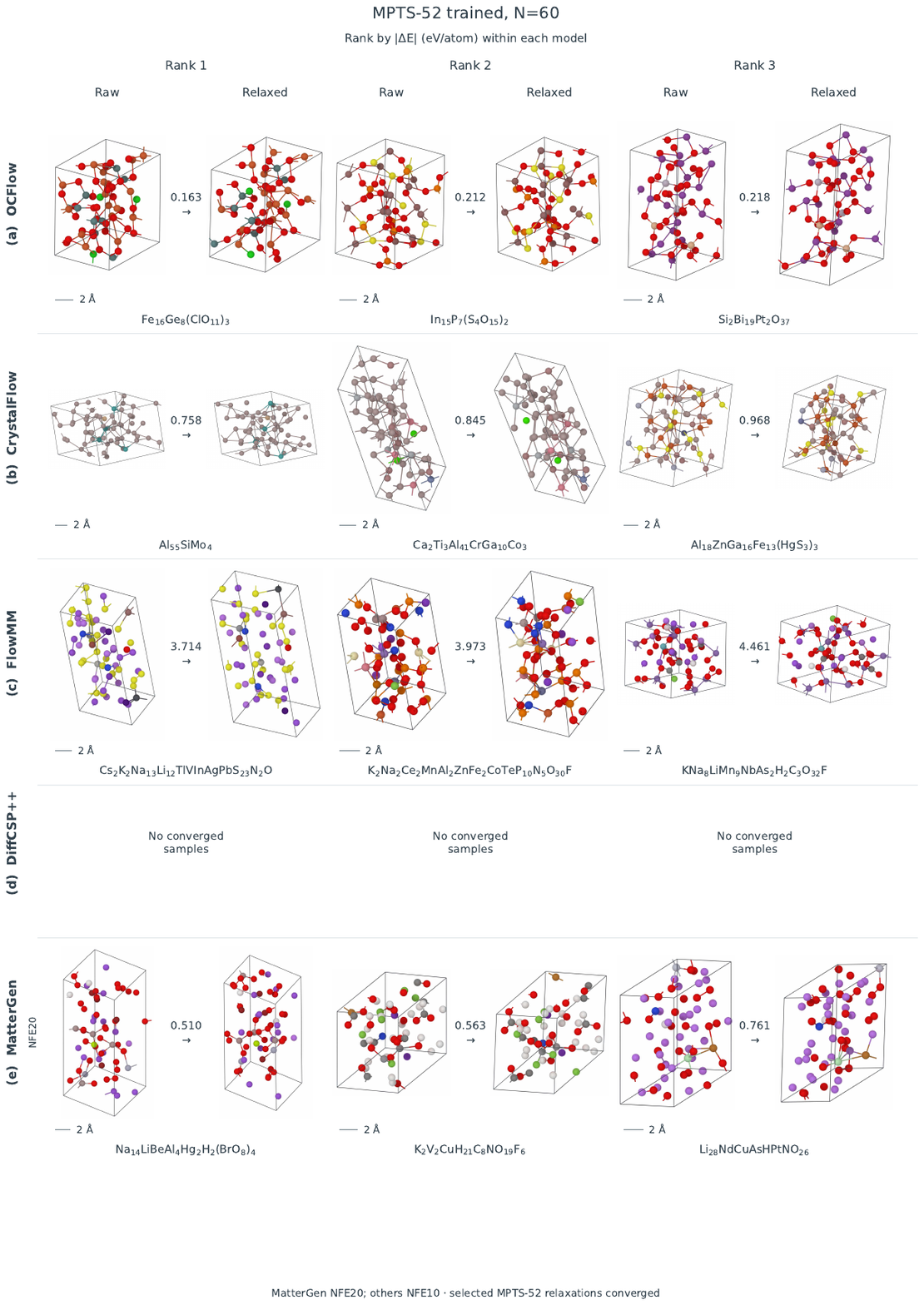}
\caption{\textbf{Generated and relaxed structures from MPTS-52-trained models at $N=60$ (ranks 1-3).} Rows show (a) OCFlow, (b) CrystalFlow, (c) FlowMM, (d) DiffCSP++, and (e) MatterGen. Selected converged samples are ranked within each model by increasing absolute per-atom energy change upon relaxation, $|\Delta E|$ (eV/atom), with raw and relaxed structures shown side by side. Values beside the arrows denote $|\Delta E|$. MatterGen uses 20 NFEs; the other models use 10 NFEs. Scale bars indicate 2~\AA. The DiffCSP++ panels are marked ``No converged samples'' for this comparison.}
\label{fig:mpts52-n60-ranks-1-3}
\end{figure}

\begin{figure}[p]
\centering
\includegraphics[width=\textwidth,height=0.80\textheight,keepaspectratio]{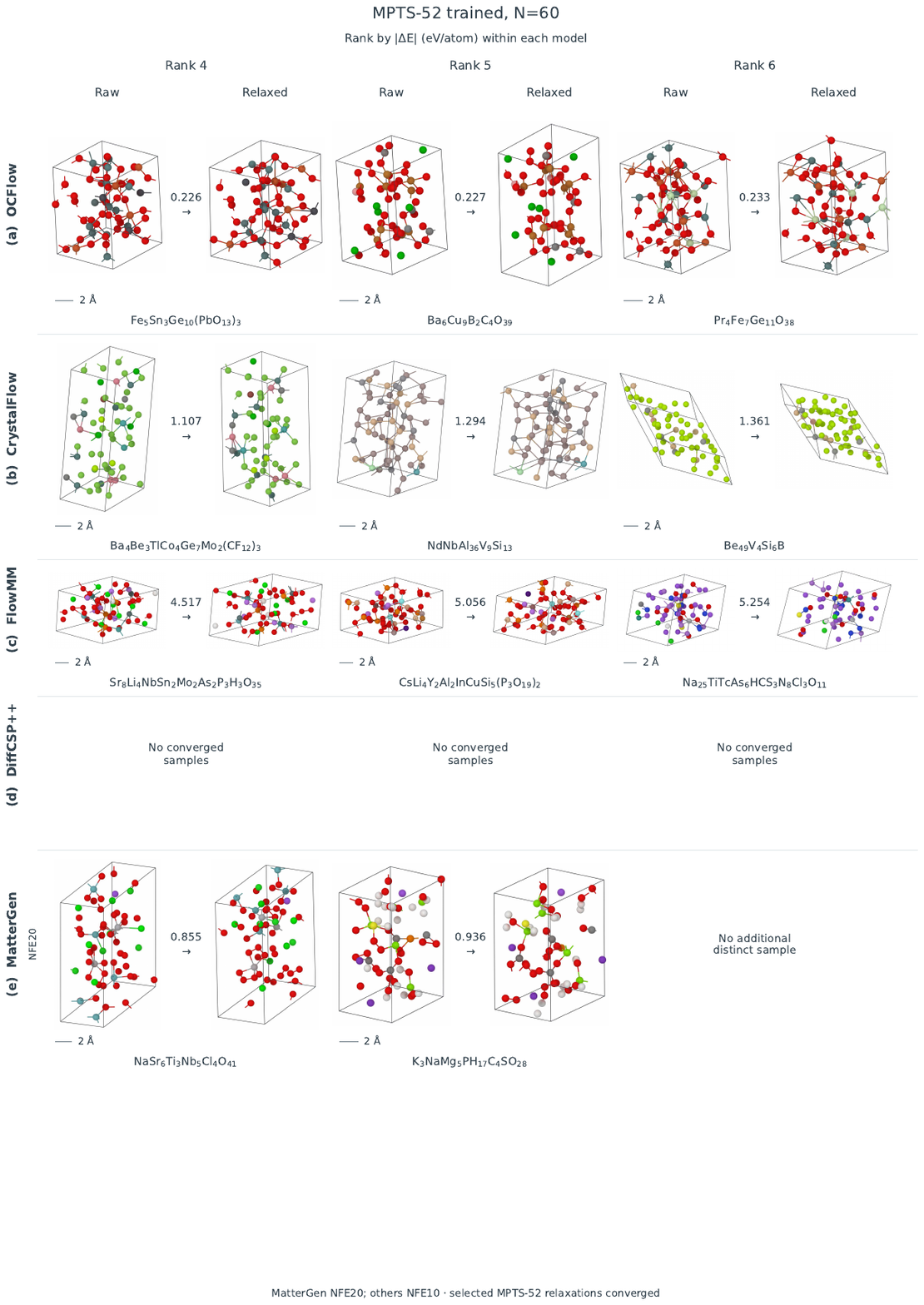}
\caption{\textbf{Generated and relaxed structures from MPTS-52-trained models at $N=60$ (ranks 4-6).} Rows show (a) OCFlow, (b) CrystalFlow, (c) FlowMM, (d) DiffCSP++, and (e) MatterGen. Selected converged samples are ranked within each model by increasing absolute per-atom energy change upon relaxation, $|\Delta E|$ (eV/atom), with raw and relaxed structures shown side by side. Values beside the arrows denote $|\Delta E|$. MatterGen uses 20 NFEs; the other models use 10 NFEs. Scale bars indicate 2~\AA. For this comparison, the DiffCSP++ panels are marked ``No converged samples'', while the MatterGen rank-6 panel is marked ``No additional distinct sample''.}
\label{fig:mpts52-n60-ranks-4-6}
\end{figure}

\begin{figure}[p]
\centering
\includegraphics[width=\textwidth,height=0.80\textheight,keepaspectratio]{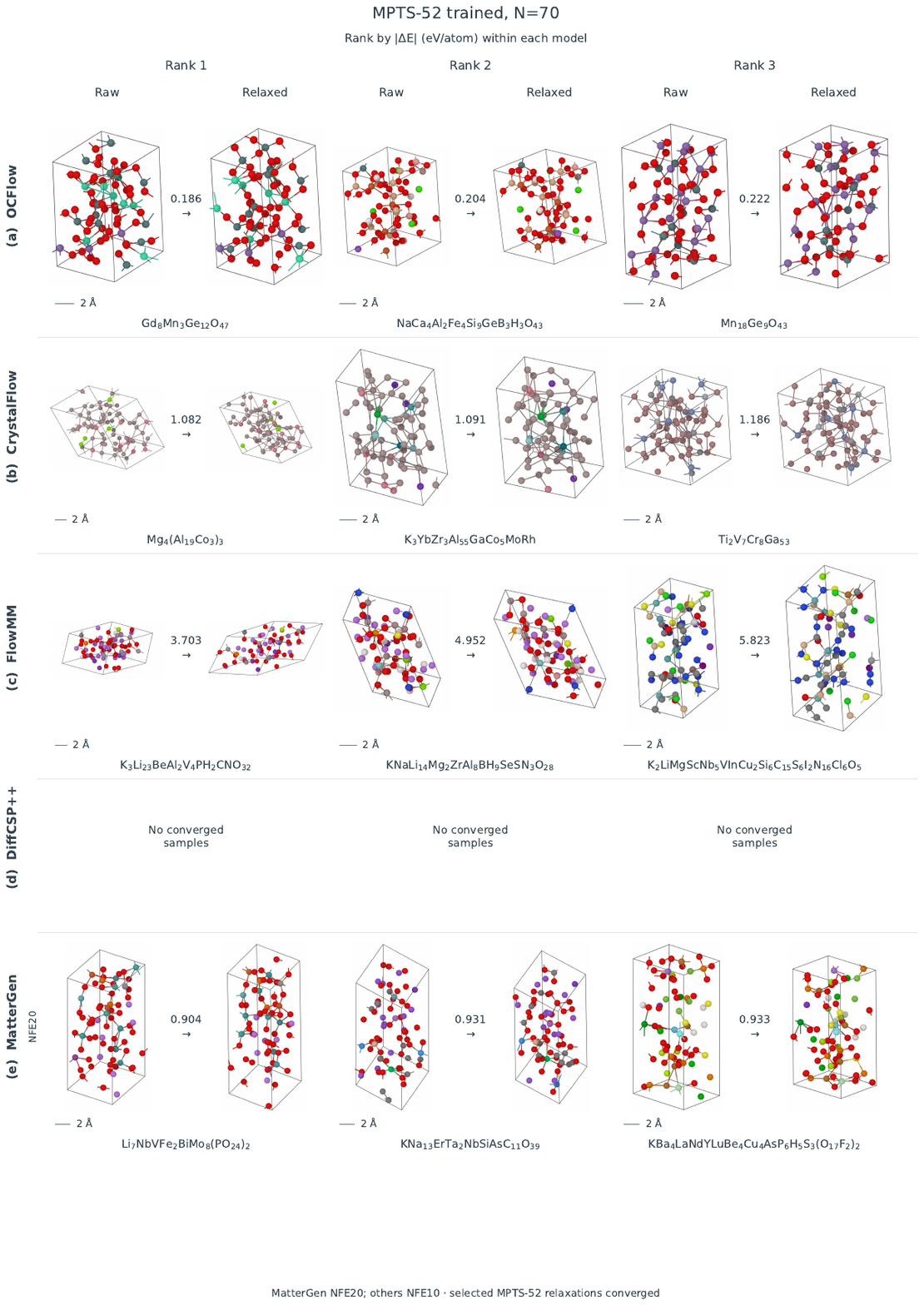}
\caption{\textbf{Generated and relaxed structures from MPTS-52-trained models at $N=70$ (ranks 1-3).} Rows show (a) OCFlow, (b) CrystalFlow, (c) FlowMM, (d) DiffCSP++, and (e) MatterGen. Selected converged samples are ranked within each model by increasing absolute per-atom energy change upon relaxation, $|\Delta E|$ (eV/atom), with raw and relaxed structures shown side by side. Values beside the arrows denote $|\Delta E|$. MatterGen uses 20 NFEs; the other models use 10 NFEs. Scale bars indicate 2~\AA. The DiffCSP++ panels are marked ``No converged samples'' for this comparison.}
\label{fig:mpts52-n70-ranks-1-3}
\end{figure}

\begin{figure}[p]
\centering
\includegraphics[width=\textwidth,height=0.80\textheight,keepaspectratio]{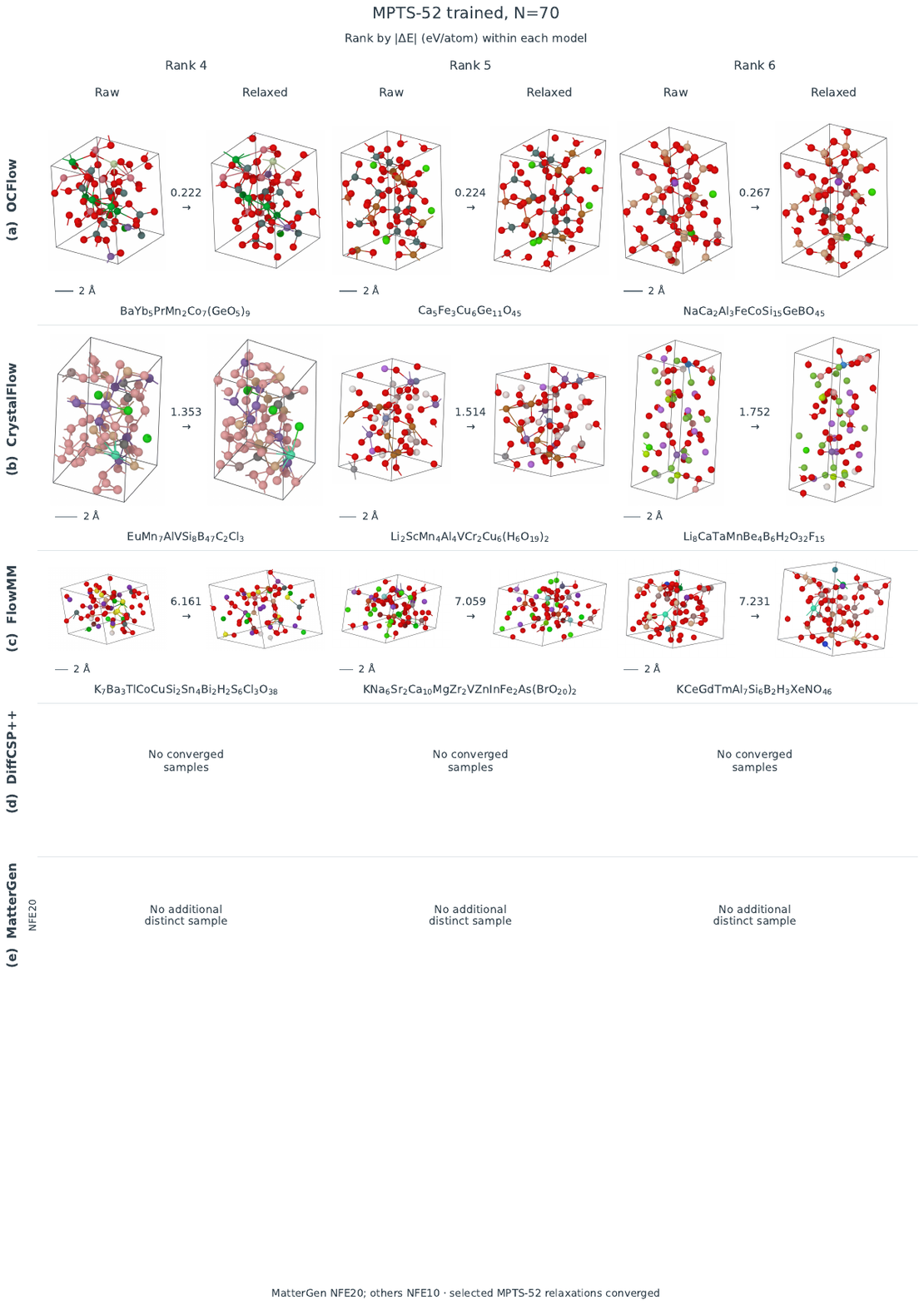}
\caption{\textbf{Generated and relaxed structures from MPTS-52-trained models at $N=70$ (ranks 4-6).} Rows show (a) OCFlow, (b) CrystalFlow, (c) FlowMM, (d) DiffCSP++, and (e) MatterGen. Selected converged samples are ranked within each model by increasing absolute per-atom energy change upon relaxation, $|\Delta E|$ (eV/atom), with raw and relaxed structures shown side by side. Values beside the arrows denote $|\Delta E|$. MatterGen uses 20 NFEs; the other models use 10 NFEs. Scale bars indicate 2~\AA. For this comparison, the DiffCSP++ panels are marked ``No converged samples'', while the MatterGen panels are marked ``No additional distinct sample''.}
\label{fig:mpts52-n70-ranks-4-6}
\end{figure}

Figures~\ref{fig:mp20-sixmodel-n30-ranks-1-3}-\ref{fig:mp20-sixmodel-n50-ranks-4-6} compare generated and relaxed structures from MP-20-trained models at $N=30$, 40, and 50.
Figures~\ref{fig:mpts52-n60-ranks-1-3}-\ref{fig:mpts52-n70-ranks-4-6} show MPTS-52-trained models at $N=60$ and 70.
All examples lie beyond the corresponding training atom counts.
Within each model, structures are selected by low $|\Delta E|$, and the MPTS-52 examples additionally require convergence.
The figures illustrate local structural changes during relaxation, while Tables~\ref{tab:indist} and~\ref{tab:ood} report overall generation quality.

\clearpage

\clearpage

\clearpage

\clearpage

\clearpage

\clearpage

\clearpage

\clearpage

\clearpage

\clearpage

\clearpage

\clearpage

\end{document}